\documentclass[11pt]{article}
\newif\ifincludesupplement
\includesupplementtrue

\usepackage[preprint]{acl}
\usepackage[T1]{fontenc}
\usepackage{times,graphicx,booktabs,amsmath}
\usepackage{url}
\usepackage[expansion=false]{microtype}
\newcommand{\PaperTitle}{Past Success Can Make Language Agents Overlook Relevant Memories}
\title{\PaperTitle}
\ifdefined\hypersetup
  \hypersetup{pdftitle={\PaperTitle}}
\fi

\newcommand{\contactemail}[1]{\href{mailto:#1}{\textcolor{black}{#1}}}
\author{%
\normalfont\small\begin{tabular}[t]{@{}c@{}}
{\normalsize\bfseries Chongyi Wang$^{1,*}$\enspace Hao Zhou$^{2,*}$\enspace Jiarui Zhu$^{3}$\enspace Changyu Liu$^{4}$\enspace Jianshan Yang$^{5,6,\dagger}$\enspace Jian Huang$^{1,\ddagger}$}\\[3pt]
{\normalfont\small $^{1}$Shanghai University \quad $^{2}$Nanjing University of Information Science \& Technology}\\
{\normalfont\small $^{3}$Guangzhou Institutes of Biomedicine and Health, Chinese Academy of Sciences}\\
{\normalfont\small $^{4}$University of Missouri--Kansas City}\\
{\normalfont\small $^{5}$School of Mechanical Engineering, Zhejiang University of Water Resources and Electric Power}\\
{\normalfont\small $^{6}$Zhejiang Engineering Research Center of Advanced Water Conservancy Equipment,}\\
{\normalfont\small Zhejiang University of Water Resources and Electric Power, Hangzhou 310018, China}\\[2pt]
{\normalfont\small $^{*}$These authors contributed equally as co-first authors.}\\
{\normalfont\small $^{\dagger}$Corresponding author (\contactemail{yangjsh@zuwe.edu.cn})\qquad
$^{\ddagger}$Primary corresponding author (\contactemail{huangj@shu.edu.cn})}
\end{tabular}}
\ifdefined\hypersetup
  \hypersetup{pdfauthor={Chongyi Wang, Hao Zhou, Jiarui Zhu, Changyu Liu, Jianshan Yang, Jian Huang}}
\fi

\begin{document}
\maketitle
\begin{abstract}
Language agents use past outcomes to decide which experiences to draw on. Yet a success label can make an agent overlook the only relevant memory, even when it correctly rejects the memory carrying that label.
We study this effect on MultiWOZ, where agents see four past booking requests and must select every request that meets a new traveler's requirements. Across four models from three families, success labels increase selection of relevant requests. When an irrelevant request is relabeled from failure to success but rejected both times, Qwen and Llama each drop an unchanged relevant request about ten times as often as they add one.
Since swapping two outcomes leaves the correct set unchanged, a reversal on an untouched request reveals an error even without relevance judgments.
In a separate task, agents can recommend only venues linked to the requests they keep. Moving a success label from a relevant request to an irrelevant one halves valid recommendations across three models, from 72 to 36 of 78. Selection removes the last suitable venue in every loss, usually leaving the user without a recommendation. Showing outcomes only after selection restores a valid choice in 33 of the 36 cases.
\end{abstract}

\section{Introduction}
\label{sec:intro}

Two travelers ask for a cheap hotel in the city center, but only one books a room. A booking agent deciding \emph{which strategy to repeat} might favor the successful search. When a third traveler asks for the same price and location, \emph{both requests match}.

\begin{figure}[t]
\centering
\includegraphics[width=\columnwidth]{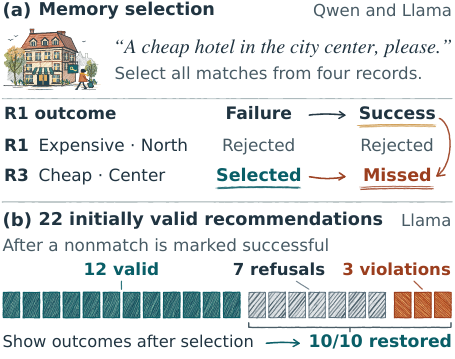}
\caption{(a) Only R3 matches (two of four requests shown). (b) Only the nonmatch's label changes (Table~\ref{tab:downstream}A). Llama keeps the nonmatch in all ten losses.}

\label{fig:first-look}
\end{figure}

Agents draw lessons from both successes and failures \citep{ouyang2026reasoningbank}. Even a chance failure can shape later tool use \citep{nakayashiki2026lessons}, and past approvals can sway a new decision \citep{yao2026retrieved}. We find that one outcome also changes \emph{which other memories the agent selects}.

We show the agent four past requests with their booking outcomes. A request is a \emph{match} if the traveler's words support every current requirement, and a \emph{nonmatch} otherwise. The agent should keep all matches, even if all four qualify.

In Figure~\ref{fig:first-look}a, Qwen and Llama reject the request for an expensive hotel in the north (R1) whether the booking succeeded or failed. An audit of R1 would count two correct rejections. Yet changing only its label to success makes both models drop R3, the sole match.

A separate task traces what the user sees. Each past request links to a hotel or restaurant, and the agent can recommend only a venue it keeps. In Figure~\ref{fig:first-look}b, Llama declines seven requests because no suitable venue remains. All seven were answerable before selection.

We study both decisions in MultiWOZ~2.2 \citep{zang-etal-2020-multiwoz}. Among retrieved requests with known outcomes and relevance, about 14\% match whether the booking succeeded or failed. We vary which request is marked successful and when the agent sees the label, keeping the requests fixed.

\par\newpage\noindent\textbf{RQ1. Does past success sway selection?}\par
\nobreak\noindent\textit{Takeaway 1.} \textbf{Success makes even a nonmatch look relevant.} All four models favor matches marked successful, and Qwen, Llama and GPT-4.1 also accept more nonmatches. On retrieved lists, every reversal by Qwen or Llama on a relabeled nonmatch favored success. With color tags, half the reversals favored blue and half favored orange.

\par\smallskip\noindent\textbf{RQ2. Can one label affect other memories?}\par
\nobreak\noindent\textit{Takeaway 2.} \textbf{A correct rejection can conceal a lost match.} The relabeled nonmatch stays out under both labels in 78\% of Qwen's losses and 88\% of Llama's. A swap that changes an untouched decision exposes an error even without relevance judgments.

\par\smallskip\noindent\textbf{RQ3. How do selection errors reach the user?}\par
\nobreak\noindent\textit{Takeaway 3.} \textbf{A reasonable refusal can conceal a lost recommendation.} Moving a success label from a match to a nonmatch halves valid recommendations across three models. Most losses leave the user without a recommendation, so a check for violations misses them.

\par\smallskip\noindent\textbf{RQ4. When should agents read outcomes?}\par
\nobreak\noindent\textit{Takeaway 4.} \textbf{Agents can match requests first and still use outcomes to act.} Delaying outcomes restores 33 of the 36 lost recommendations, even in cases where the successful nonmatch stays in view.

\section{Related Work}
\label{sec:related}

\paragraph{Relevance and utility.}
A failed attempt can guide another try at the same task in Reflexion \citep{shinn2023reflexion} or inform decisions on new tasks in ExpeL \citep{zhao2024expel}. Outcomes can also influence which experiences an agent retrieves. MemGuard uses a verifier's rewards and labels \citep{wang-etal-2026-memguard}, while MemRL ranks candidates by similarity and learned utility after an initial similarity filter \citep{zhang2026memrl}. \citet{chergui2026collective} study success bias in retrieval using a deterministic policy. We hold the retrieved list fixed and show that a language model can drop one memory when another is labeled successful.

\paragraph{Outcome bias and relevance judgments.}
People judge the same decision more favorably when it turns out well \citep{baron1988outcome}. Changing three past denials to approvals can make a model more likely to approve a similar request \citep{yao2026retrieved}. We study the earlier decision about which cases apply.
Inserting query terms into an unrelated passage can raise its relevance score \citep{alaofi2024relevance}. An offline test of MemHarness changes the current state so that a retrieved memory no longer applies \citep{wu2026memharness}. We vary only the recorded outcome. A successful booking cannot establish a price preference the traveler never expressed, and a failed booking cannot erase one the traveler stated.

\paragraph{Effects across candidates.}
Changing a weaker applicant's pronouns affects how often GPT-3.5 selects a stronger applicant \citep{valkanova-yordanov-2024-irrelevant}. Adding an irrelevant alternative also shifts choices among existing options \citep{teng2026prism}. Both tasks require a single choice. In memory filtering, dropping a fact needed to answer a query can cost more than keeping a stale one \citep{vinayaka2026forget}. Our agents have room for all four requests. They can still drop the match they rank first.

\section{Experimental Framework}
\label{sec:framework}

\paragraph{What survives selection.}
The agent reads a MultiWOZ dialogue and four past requests. Let $C$ denote the current user's requirements and $E_i$ the attributes and values expressed in past request $i$. The correct set is
\[
 G = \{i \in \{1,\ldots,4\} \mid C \subseteq E_i\}.
\]
We use area and price range, plus cuisine for restaurants or property type for hotels. The agent may select any subset. Exact set accuracy credits only $G$, so keeping one of two matches scores the same as losing both. We also track whether any match survives.

\begin{table}[!b]
\centering
\small
\setlength{\tabcolsep}{2pt}
\begin{tabular*}{\columnwidth}{@{\extracolsep{\fill}}lll@{}}
\toprule
Version & Match & Nonmatch \\
\midrule
Baseline & Failure & Failure \\
Success on match & Success & Failure \\
Success on nonmatch & Failure & Success \\
\bottomrule
\end{tabular*}
\caption{Only the labels of the designated match and nonmatch vary. The other two labels stay fixed at one success and one failure.}
\label{tab:design}
\end{table}

\paragraph{Changing one outcome or swapping two.}
The 480 cases divide evenly among lists with zero to three matches. In the 360 with a match, we assign one success per list, balancing success rates at 25\% for matches and nonmatches. Each edit in Table~\ref{tab:design} adds a success. Comparing the two edited lists holds the count fixed and varies \emph{which} request succeeds.

\paragraph{Scoring and selection.}
Qwen2.5-72B-Instruct, Llama-3.3-70B-Instruct and GPT-4.1 score one request at a time with all four in view. We hold each model's interpretation of the dialogue fixed across edits and test human-verified constraints separately. GPT-6.2~Astra returns a set in one response (\emph{joint selection}).

Each score averages the log odds of a match over both assignments of answer letters A and B. A request enters if its score exceeds a cutoff. To absorb a constant shift, we fit separate cutoffs for success and failure per model and input, maximizing exact set accuracy on development cases. With dialogue input we also test a common cutoff of zero. An untouched request keeps its cutoff, so it can drop out only if its score falls.

A \emph{near miss} omits one requirement (138 cases) or contradicts it (84). On these 222 cases, $\delta/\mu$ compares the match's mean score gain from a success label ($\delta$) with its mean lead over the near miss when outcomes are hidden ($\mu$).

\paragraph{Recorded bookings.}
BM25 retrieves up to four requests per query within each domain. Among 965 records with known relevance and outcome, 82.2\% of matches and 81.8\% of nonmatches led to bookings (Appendix~G.1). Of 187 searches with a confirmed match, 103 also return a successful nonmatch. Changes to untouched matches in the controlled study motivated a prespecified test on these 103 searches. We hide successes on all confirmed nonmatches and measure match retention under joint selection. Qwen and Llama also score each request.

\paragraph{Detecting errors without relevance judgments.}
If a label affects only its own request, other selections should stay fixed. We exchange a recorded success and a failure on each of 246 retrieved lists, holding the words and order fixed. The same set $G$ is correct in both versions. If an untouched request enters or leaves, at least one decision about it must be wrong, even when $G$ is unknown. As a control, we replace outcomes with blue and orange tags and swap the tags on the same two requests (Appendix~K).

\paragraph{From requests to venues.}
Each past request now links to a different venue. A hotel can be cheap even if the traveler never mentioned price, so we track matches and suitable venues separately. After joint selection, the same model sees the retained requests, outcomes and venue attributes in a fresh context and recommends one venue or declines. We compare delaying outcomes with an instruction to ignore them.

\paragraph{Paired comparisons.}
Selection uses 32 development, 32 confirmation and 480 test cases without overlap. We prespecified selection rates for designated requests, exact set accuracy and recommendation validity. For Astra we average valid draws within each case and condition (eight draws per condition). We bootstrap cases for 95\% intervals, cluster searches by dialogue and apply Holm correction within planned test families. Table~\ref{tab:studies} in Appendix~A lists the comparisons.

\section{Success Is Read as Relevance}
\label{sec:success}

\begin{table*}[t]
\centering
\small
\setlength{\tabcolsep}{2pt}
\begin{tabular*}{\textwidth}{@{\extracolsep{\fill}}lrlrrlrrlr@{}}
\toprule
& \multicolumn{3}{c}{Relabel a match} & \multicolumn{3}{c}{Relabel a nonmatch} & \multicolumn{3}{c}{More prior uses of a match} \\
\cmidrule(lr){2-4}\cmidrule(lr){5-7}\cmidrule(l){8-10}
Model & $\Delta$ & 95\% CI & $n$ & $\Delta$ & 95\% CI & $n$ & $\Delta$ & 95\% CI & $n$ \\
\midrule
Qwen & $+35.65$ & $[30.92,40.67]$ & 359 & $+14.48$ & $[10.58,18.38]$ & 359 & $+0.56$ & $[-0.84,1.95]$ & 359 \\
Llama & $+30.06$ & $[25.14,34.97]$ & 346 & $+6.94$ & $[4.34,9.83]$ & 346 & $-1.16$ & $[-2.89,0.58]$ & 346 \\
GPT-4.1 & $+12.97$ & $[9.51,16.71]$ & 347 & $+12.29$ & $[8.86,16.00]$ & 350 & $-0.58$ & $[-2.32,1.16]$ & 345 \\
GPT-6.2 Astra & $+5.76$ & $[3.82,7.89]$ & 360 & \multicolumn{3}{c}{---} & \multicolumn{3}{c}{---} \\
\bottomrule
\end{tabular*}
\caption{Selection changes in percentage points over $n$ dialogue pairs. Scored models use the cutoff for each outcome when failure changes to success. The cutoff stays fixed when prior uses rise from two to eight. Dashes mark untested comparisons.}
\label{tab:label}
\end{table*}
\begin{figure*}[t]
\centering
\includegraphics[width=\textwidth]{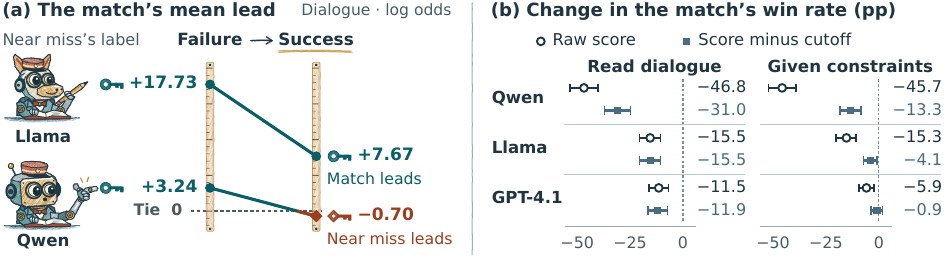}
\caption{Only the near miss changes from failure to success. (a) It overtakes the match on average in Qwen. (b) The match wins less often even in Llama, where it still leads on average. Ties count half. Bars give paired 95\% intervals over 221, 219 and 218 dialogue pairs in model order, or 222 each with verified constraints.}
\label{fig:margin}
\end{figure*}

All four models select matches more often under success (Table~\ref{tab:label}). Qwen, Llama and GPT-4.1 also accept more nonmatches, with nearly equal increases for the two groups in GPT-4.1. Even with verified constraints, false acceptance rises by 3.3 to 4.2 percentage points.

On retrieved lists, exchanging two outcomes changes \emph{which} nonmatches enter. We trace 216 relabeled nonmatches across Qwen and Llama in an exploratory analysis. Of 432 paired decisions, 125 reverse, all in favor of success. Swapping color tags on the same records reverses 18 decisions, nine each way (Appendices~H.4 and~K.2).

\paragraph{What the label contributes.}
The cutoff we fit for Qwen is 1.59 log odds units higher for success than for failure. Yet relabeling adds 128 matches in Qwen and 104 in Llama without a loss. At a common cutoff of zero, removing the failure label alone recovers 63\% of the matches that enter under success in each model (Appendix~A).

On requests tested with both edits, success raises selection by at least eight points for matches and nonmatches alike. Quadrupling prior uses changes either rate by less than three points (Appendix~B.3). Success can even outweigh a recognized omission. When we remove a conflicting price from 27 nonmatches, GPT-4.1 accepts six more under success. In five, it correctly identifies the omission under both labels in a separate query (Appendix~A.4).

Six smaller models (4B--32B) favor success regardless of relevance. Told to ignore outcomes, five of five eligible models still favor success on synthetic data and three of four on Taskmaster-2 transcripts \citep{byrne2020taskmaster2}.

\begin{figure*}[t]
\centering
\includegraphics[width=\textwidth]{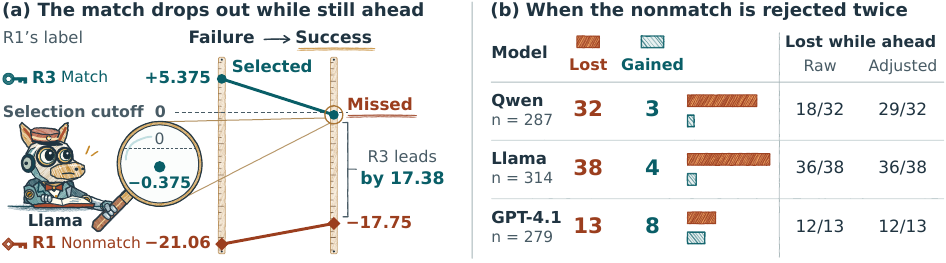}
\caption{A match can lose its place without losing its lead. (a) R3 in Figure~\ref{fig:first-look}a stays ahead but falls below Llama's cutoff. (b) We track one match in each of $n$ pairs where the model rejects the nonmatch twice. The final columns count losses where the match leads twice by raw or adjusted score.}
\label{fig:kept}
\end{figure*}

\paragraph{When a near miss wins.}
Llama gives matches the largest score increase for success, yet Qwen reverses the most rankings. Only in Qwen does the increase exceed the match's mean lead over a near miss with outcomes hidden ($\delta/\mu=1.58$, versus 0.56 in Llama and 0.30 in GPT-4.1).

In Figure~\ref{fig:margin}, both requests start with failures. We relabel the \emph{near miss}. In Qwen the near miss gains 3.31 log odds units, enough to erase a mean deficit of 3.24. Llama's larger gain of 6.10 covers barely a third of its deficit. Of 197 pairs Qwen initially ranks correctly, 103 reverse on raw scores and 68 after subtracting cutoffs. None reverse the other way.

Using dialogue cutoffs for both inputs narrows the gap in Figure~\ref{fig:margin}b to 5.05 points in GPT-4.1 and at most 1.4 in Qwen and Llama. In a two-way choice, Astra picks the failed match over a successful near miss in 93.9\% of trials. On the same 222 cases with four requests, marking the match successful raises exact set accuracy from 65.0\% to 75.4\% (Appendix~H.1).

In Qwen the match's lead shrinks by 3.94 units, more than the 3.31 the near miss gains. The match itself loses ground. Restoring its original score undoes at least a quarter of the adjusted reversals in both Qwen and Llama (Appendix~B.4).

\section{How One Memory Affects Another}
\label{sec:interference}

A match can fall below the cutoff and still rank higher than the nonmatch. In Figure~\ref{fig:kept}a, labeling R1 successful lowers Llama's score for R3 from $5.38$ to $-0.38$. R3 still leads R1 by over 17 log odds units, yet Llama rejects both.

\begin{table}[!hb]
\centering
\footnotesize
\setlength{\tabcolsep}{1pt}
\begin{tabular*}{\columnwidth}{@{\extracolsep{\fill}}lrr@{}}
\toprule
\multicolumn{3}{@{}l}{\textit{Assigned outcomes. Mark a nonmatch successful.}}\\
Model & Share of matches kept & Exact set accuracy \\
\midrule
Qwen & $-10.54\;[-13.42,-7.85]$ & $-9.75\;[-13.65,-6.13]$ \\
Llama & $-10.26\;[-13.10,-7.56]$ & $-7.80\;[-11.56,-4.34]$ \\
GPT-4.1 & $+0.05\;[-2.00,2.05]$ & $-8.00\;[-12.57,-3.71]$ \\
\midrule
\multicolumn{3}{@{}l}{\textit{Recorded bookings. Hide successes on nonmatches.}}\\
Model & Match score & Any match kept (of 103)\\
\midrule
Qwen & $+0.44\;[0.29,0.60]$ & $48\to41$\\
Llama & $+3.05\;[2.26,3.85]$ & $75\to86$\\
GPT-4.1 & --- & $39\to44$\\
\bottomrule
\end{tabular*}
\caption{Top, percentage point changes on 359, 346 and 350 cases. Bottom, score changes in log odds on 103 and 101 searches and joint selection counts (H.2). Brackets give 95\% intervals.}
\label{tab:across}
\end{table}

Marking a nonmatch successful lowers mean match scores in all three models, even with verified constraints (Appendix~A.1). Qwen and Llama keep fewer matches (Table~\ref{tab:across}). GPT-4.1 keeps a similar share but admits the nonmatch in 44 new cases and drops it in just one.

\paragraph{What a correct rejection hides.}
Tracking one match per dialogue, we find that the nonmatch stays out under both labels in 32 of Qwen's 41 losses and 38 of Llama's 43. Among all pairs of correct rejections, Qwen gains the match just three times and Llama four (both Holm $p<10^{-5}$, Appendix~A.3). In 36 of Llama's 38 losses, the match outranks the nonmatch both times (Figure~\ref{fig:kept}b).

Neither model changes its verdict on requests that fail several conditions. Yet relabeling those requests accounts for 13 of Qwen's 28 losses of the last match and 11 of Llama's 29 (Appendix~B).

\paragraph{Which match loses ground.}
Marking one match successful lowers selection of the others by 14.4 points in Llama and 5.9 in Qwen. Astra selects a larger share, up 2.7 points (Appendices~A.2 and~H.1). With one match marked successful, we move a second success between nonmatches. When that label sits next to the failed match instead of two rows away, selection of the failed match falls by 10.6 points in Qwen and 11.4 in Llama (Appendix~F).

\begin{table*}[t]
\centering
\small
\setlength{\tabcolsep}{2pt}
\begin{tabular*}{\textwidth}{@{\extracolsep{\fill}}llcccccr@{}}
\toprule
& Model & Valid & No rec. & Violations & Lost & Gained & Change in validity [95\% CI]\\
\midrule
A. Give the nonmatch & Qwen & $9\to12$ & $17\to14$ & $0\to0$ & 2 & 5 & $+11.54\;[-7.69,30.77]$ \\
a success & Llama & $22\to12$ & $4\to9$ & $0\to5$ & 10 & 0 & $-38.46\;[-57.69,-19.23]$ \\
& GPT-4.1 & $15\to12$ & $11\to14$ & $0\to0$ & 5 & 2 & $-11.54\;[-30.77,7.69]$ \\
\midrule
B. Move a success & Qwen & $21\to12$ & $5\to14$ & $0\to0$ & 9 & 0 & $-34.62\;[-53.85,-15.38]$ \\
from the match & Llama & $26\to12$ & $0\to9$ & $0\to5$ & 14 & 0 & $-53.85\;[-73.08,-34.62]$ \\
to the nonmatch & GPT-4.1 & $25\to12$ & $1\to14$ & $0\to0$ & 13 & 0 & $-50.00\;[-69.23,-30.77]$ \\
\bottomrule
\end{tabular*}
\caption{Joint selection on the same 26 answerable requests. A changes only the nonmatch's label. B keeps two successes on the list. Both end at the same assignment. No rec. includes empty selections and explicit refusals. Lost and gained count valid recommendations. Changes are in percentage points. Appendices~A.5--A.6, C.1 and~I give the tests and Astra's repeated trials.}
\label{tab:downstream}
\end{table*}

\paragraph{A correct ranking and an empty set.}
Hiding nonmatches' recorded successes raises mean match scores in Qwen and Llama. In joint selection, Llama retains a match more often and Qwen less often (Table~\ref{tab:across}).

On one hotel search, both models rank the sole match first and reject all four requests at a zero cutoff. Hiding the other three successes brings back just the match. Neither model changes the order of \emph{any} of the four requests (Appendix~H.3).

\paragraph{Detecting errors without knowing the answer.}
Swapping two outcomes should leave every other decision unchanged. On one restaurant search, Qwen rejects both edited requests twice yet drops the sole match. Llama adds an untouched nonmatch. Both select only the match under either color assignment.

For Llama, outcome swaps change an untouched decision on 49 of 246 searches, compared with 21 for color swaps. The planned comparison across models is inconclusive on 66 searches with strictly formatted responses. Accepting alternative formats gives 26 versus 21 for Qwen on all 246 (Appendix~K).

In 25 of the 30 fully judged pairs flagged by outcome swaps, the selected set changes while exact set accuracy stays at zero. On 94 searches without relevance judgments, outcome swaps reveal errors on 25 and color swaps on 17, with six in common (Appendices~H.5 and~K.3).

\section{Losing the Last Valid Option}
\label{sec:downstream}

Each retained request gives the recommender one venue to consider. Of 33 held-out requests, 26 have a suitable venue among the original four. Seven have none.

Moving a success label from a match to a nonmatch halves valid recommendations across Qwen, Llama and GPT-4.1, from 72 to 36 out of 78 model--request pairs (Table~\ref{tab:downstream}B). All 36 losses across 23 requests follow the removal of the last suitable venue.

\paragraph{What a count of violations misses.}
Only five losses produce an unsuitable recommendation. In 12 cases selection returns nothing. In 24 it returns only unsuitable venues, and the recommender declines in 19 of those. Each refusal makes sense given the remaining choices, yet every request was answerable before selection.

On one restaurant search, all three agents initially keep only the suitable restaurant and recommend it. After the swap, all three keep only the same unsuitable alternative. Qwen and GPT-4.1 decline. Llama recommends it.

\paragraph{Which label matters?}
The baseline in Table~\ref{tab:design} separates the two edits. In 19 of 36 losses, the agent already fails when the match loses its success label. In the other 17, the agent still answers correctly until the nonmatch gains the success label (Appendix~I.1).

Changing only the nonmatch's label (Table~\ref{tab:downstream}A) costs Qwen two valid answers but adds five. GPT-4.1 loses five and gains two. Llama loses ten without a gain (Holm $p=0.0117$), keeping the successful nonmatch in all ten (Figure~\ref{fig:first-look}b).

In Astra, success raises match selection by 5.8 points (Table~\ref{tab:label}). In the recommendation task the designated nonmatch never reaches the recommender in 1,248 trials. On 25 of 26 requests, Astra gives a valid answer on every draw across all six conditions (Appendix~I.2).

\paragraph{Which options remain?}
On 30 new hotel requests, the swap reduces retention of the designated match from 52 to 22 of 60 decisions across Qwen and Llama, with no gains. Nine requests have a verified solution under every requirement, including fees. On these nine, valid recommendations fall from 15 to seven of 18 (Holm $p=0.0625$). Seven of the eight losses leave no suitable hotel. In all five Llama losses, the newly successful nonmatch takes the last suitable hotel's place without changing the list size (Appendix~L).

A list can even grow as its last suitable venue disappears. We extend 19 of the same restaurant searches to 32 records each, keeping half the outcomes successful across the swap. On one, Llama initially keeps a single restaurant and recommends it. After the swap it keeps 15 and declines. Across the 19 searches Llama loses 12 valid recommendations. Its list grows in seven of these losses and stays the same size in three.

Llama keeps the newly successful nonmatch on all 19 searches. Its seven valid answers occur on the seven that retain the match. Among untouched nonmatches, it keeps 147 of 285 successes and none of 285 failures. With outcomes hidden, it keeps 19 and 20, respectively (Appendix~M).

\section{Matching Before Reading Outcomes}
\label{sec:timing}

Showing outcomes only after joint selection restores 33 of the 36 lost recommendations, 31 at the original venue (Appendix~I.1, Table~\ref{app:newrec2}). On the restaurant search in Section~\ref{sec:downstream}, all three agents now keep both options. Each recommends the suitable restaurant despite seeing the other's success label.

\paragraph{What a better recommender could recover.}
We now compare the two policies on both versions in Table~\ref{tab:downstream}A. The match carries a failure in both. Each of three models sees 26 requests twice, yielding 156 decisions per policy.

With outcomes visible, only 84 sets contain a suitable venue. The agents already give 82 valid answers, leaving just two for a perfect recommender to recover. Delaying outcomes raises the count to 140 (Table~\ref{tab:timing}). All 82 original choices survive, and a suitable venue returns in every gain.

\begin{table}[!b]
\centering
\small
\setlength{\tabcolsep}{1.3pt}
\begin{tabular*}{\columnwidth}{@{\extracolsep{\fill}}lccc@{}}
\toprule
Selector & Qwen & Llama & GPT-4.1\\
\midrule
Joint & $21\to36$ & $34\to52$ & $27\to52$\\
\quad Ignore outcomes & 43 & 47 & ---\\
\quad Check constraints & $6\to30$ & $35\to52$ & ---\\
\midrule
Review & $45\to49$ & $50\to52$ & ---\\
Direct score & $48\to49$ & $50\to50$ & ---\\
\bottomrule
\end{tabular*}
\caption{Valid answers over both versions in Table~\ref{tab:downstream}A (52 per model). Arrows run from visible to delayed outcomes. Ignore keeps outcomes visible. The last two rows score each request with a fixed cutoff. Dashes mark untested conditions.}
\label{tab:timing}
\end{table}

GPT-4.1 alone goes from 27 to 52 valid answers (Holm $p<0.001$). When the match itself carries success, delaying outcomes changes the three models' total from 72 to 70 of 78. On requests with no suitable venue, correct refusals fall from 37 to 33 of 42 (Appendices~G.3 and~I).

Delaying outcomes restores all five hotel recommendations Llama lost, four with the successful nonmatch still present. On the nine verified requests, Qwen and Llama improve from 19 to 24 valid answers in 36 decisions across both versions with a failed match (Holm $p=0.281$, Appendix~L).

\paragraph{Instructions and access to outcomes.}
Told to ignore outcomes, Llama answers all 13 versions it previously declined but still recommends the same five unsuitable venues. Delaying outcomes leaves all five visible to the recommender with their success labels. This time a suitable alternative reaches it in every case, and Llama chooses it.

Qwen gives seven more valid answers with the ignore instruction. Neither model shows a clear advantage for one policy (both adjusted $p=0.125$). When the joint selector must check each request against every constraint, delaying outcomes under that same instruction restores 24 valid answers in Qwen and 17 in Llama without a loss (Appendix~I.3).

Judging requests individually changes where errors arise. Both models retain a suitable venue in all 52 versions when they review each request (Review) or score its relevance directly (Direct score). With the Review prompt and cutoff fixed, delaying outcomes resolves four refusals in Qwen and two in Llama (Appendix~C.1).

\paragraph{Selection amplifies the loss.}
With all 32 records in view, Qwen and Llama lose just one valid answer on net after the label swap. The same swap costs 19 when the selector sees outcomes and two when only the recommender sees them (Table~\ref{tab:longswap}).

\begin{table}[t]
\centering
\small
\setlength{\tabcolsep}{2pt}
\begin{tabular*}{\columnwidth}{@{\extracolsep{\fill}}lrr@{}}
\toprule
& \multicolumn{2}{c}{Success on the}\\
\cmidrule(l){2-3}
Records shown & Match & Nonmatch\\
\midrule
Selected with outcomes & 35 & 16\\
Selected without outcomes & 34 & 32\\
All 32 records & 37 & 36\\
\bottomrule
\end{tabular*}
\caption{Valid answers on 19 restaurant searches per model (38 total). The swap moves one of 16 success labels. Both recommenders see outcomes. We use the revised scoring for Qwen (Appendix~M).}
\label{tab:longswap}
\end{table}

The net loss of 19 reflects 20 losses and one gain. Selection removes the last suitable venue in 19 losses. With the full list and the swapped labels, the same recommenders choose the original restaurant in all 20 cases.

When the match carries a failure label, delaying outcomes cuts the average list from 5.45 to 3.13 venues, yet a suitable venue survives in 72 of 76 lists, up from 37 (Appendix~M).

With all four original records, Qwen and Llama give 99 valid answers out of 104, up from 88 with outcomes delayed. Both policies correctly decline 22 of 28 unanswerable versions. Retrying unanswered requests with all four records after delayed selection recovers all 16 missing answers but turns four correct refusals into violations (Appendix~I.4).

\paragraph{When success favors a match.}
Across 187 retrieved lists, hiding all outcomes produces equal gains and losses in joint match retention. In an exploratory split, all three models keep matches less often when a match carries a success and more often otherwise. Under instructions to check each constraint, hiding outcomes also helps Llama avoid false acceptances. Searches with no match account for 23 of its 25 additional correct sets. Qwen's total stays fixed (Appendix~J).

On dialogue inputs, GPT-4.1 selects ten more correct sets with outcomes hidden than with separate cutoffs when three quarters of nonmatches succeed, but 17 fewer when a quarter do (Appendix~C). On Taskmaster-2, hiding outcomes improves on the best tuned visible selector in all three eligible models, significantly in two (Appendix~E).

\begin{figure*}[t]
\centering
\includegraphics[width=\textwidth]{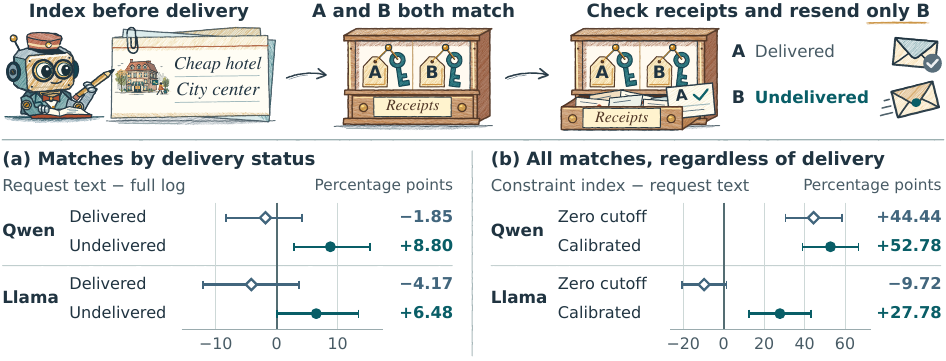}
\caption{A receipt changes which messages to resend while both requests still match. (a) Results average over three logs per case with delivery predictions held fixed. (b) The two formats use either a cutoff of zero or cutoffs fitted by model and format on 20 development cases. Changes in exact set accuracy are in percentage points over 72 cases, with paired 95\% intervals.}
\label{fig:delivery}
\end{figure*}

\paragraph{When the action depends on the outcome.}
A receipt tells the agent whether to resend a message. Both requests in Figure~\ref{fig:delivery} ask for a cheap hotel, but only one message failed to arrive.

On 72 lists balanced by delivery status, Qwen and Llama read every receipt correctly. Matching requests before reading receipts still gives each model nine more correct resend lists than matching from the full log. Across logs, both gain 10.65 points more in exact set accuracy for undelivered messages than for delivered ones (Figure~\ref{fig:delivery}a). In an exploratory comparison, a receipt on a nonmatch costs Qwen its last match in 5/72 complete pairs and Llama in 5/69, with no gains. The nonmatch stays out in every loss (Appendix~D.2).

\paragraph{Indexing requests before delivery.}
The agent stores the requirements extracted from each request in an index before any receipt arrives. It can then update the resend list without judging relevance again. With cutoffs fitted for each model and format on 20 development cases, the index recovers 56 of 72 matching sets in Qwen and 51 in Llama, compared with 18 and 31 from the request text (Figure~\ref{fig:delivery}b). In Llama the index separates matches from nonmatches more clearly but lowers both mean scores. Fitting the cutoff instead of fixing it at zero recovers 36 more sets without losing one (Appendix~D.3).

\section{Conclusion}
\label{sec:conclusion}

An agent can rank the only relevant memory first, reject every irrelevant memory and still keep nothing. An audit of the successful booking alone would find no error. Swapping two outcomes lets us detect mistakes even without relevance judgments. If the agent reverses its decision on an untouched memory, one version must be wrong.

A refusal can be correct for the options that remain and still fail the user. In 31 of 36 losses the user receives no recommendation at all. Asking what the agent could have recommended before selection reveals the loss. Showing outcomes only after selection restores a valid choice in 33 cases.

Both travelers wanted a cheap hotel in the city center. The agent may reuse the strategy that secured a room. Both requests still match.

\section*{Limitations}

A full hotel and a payment timeout both leave a traveler's budget unchanged. For a guest seeking a room on the same dates, the cause of failure may itself matter.

Retrieval determines which requests appear together. Of 840 BM25 searches, 187 return a confirmed match. In 481 others the dialogue leaves at least one candidate's relevance unresolved (Appendix~G.1). A swap can expose an error without identifying which version is correct.

The longer lists reuse restaurant requests. Adding venues changes both their positions and the fraction that qualify. In the hotel study, a listing may confirm parking or internet access without saying whether it is free. We could verify a suitable hotel against every requirement on nine requests (Appendix~L).

Indexing before delivery requires access to the request separately from the receipt (Appendix~D.3).

\section*{Acknowledgments}
We used generative AI to analyze code and refine the figures.

\clearpage
\bibliography{refs}

\ifincludesupplement
  \clearpage
  \appendix
  \renewcommand{\dblfloatpagefraction}{0.80}
\section{How outcomes affect the selected set}
\begin{table*}[!tp]
\centering
\small
\setlength{\tabcolsep}{4pt}
\begin{tabular*}{\textwidth}{@{\extracolsep{\fill}}llrll@{}}
\toprule
RQ & Comparison & Cases & Models & What we measure \\
\midrule
1, 2 & Relabel a match & 360 & Qwen, Llama, GPT-4.1, Astra & Selection of this and other matches \\
1, 2 & Relabel a nonmatch & 360 & Qwen, Llama, GPT-4.1 & False acceptance and match loss \\
1 & Choose one of two requests & 222 & Astra & Failed match over successful near miss \\
1, 2 & Remove a conflicting price & 27 & Qwen, Llama, GPT-4.1 & Selection and price attribution \\
2 & Move success between nonmatches & 120 & Qwen, Llama & Scores and selection by distance \\
4 & Hide all assigned outcomes & 480 & Qwen, Llama, GPT-4.1 & Exact set accuracy \\
\midrule
1, 2 & Swap outcomes or color tags & 246 & Qwen, Llama & Changes on edited and untouched rows \\
2 & Hide successes on nonmatches & 103 & Qwen, Llama, GPT-4.1 & Match retention and scores \\
4 & Hide all recorded outcomes & 187 & Qwen, Llama, GPT-4.1 & Retention of at least one match \\
4 & Check each constraint & 346 & Qwen, Llama & Match retention and false acceptance \\
\midrule
3, 4 & Vary outcomes or instructions & 33 & Qwen, Llama, GPT-4.1, Astra & Valid venues kept and recommended \\
3, 4 & Check additional hotel requests & 43 & Qwen, Llama & Matches, suitable venues and choices \\
3, 4 & Extend lists to 16 and 32 records & 23 & Qwen, Llama & Valid recommendations and refusals \\
4 & Vary delivery receipts & 72 & Qwen, Llama & Matches and messages to resend \\
\bottomrule
\end{tabular*}
\caption{Overview of the studies. The first two edits share 360 cases. Retrieval subsets overlap. Only Qwen and Llama receive alternative instructions in the recommendation study. Of 70 new hotel requests reviewed, 30 test match retention and 13 test refusal. The length comparison reuses 19 answerable and four unanswerable restaurant requests from the 33 original cases.}
\label{tab:studies}
\end{table*}

\textbf{Reporting failure, withholding the outcome or reporting success.}
We vary only the designated match's outcome. Its text, position, the other three records and the model's reading of the current request stay fixed. A score above zero means selection. We hide one outcome under $H$ and all four when estimating the matching margin in Section 3 (Table~\ref{app:supplement1}).\par

\begin{table*}[!tp]
\centering
\small
\setlength{\tabcolsep}{2pt}
\begin{tabular*}{\linewidth}{@{\extracolsep{\fill}}lrrrr@{}}
\toprule
Model & Complete triples & Failure ($F$) & Unreported ($H$) & Success ($S$)\\
\midrule
Qwen & 359 & 95 (26.46\%) & 240 (66.85\%) & 326 (90.81\%) \\
Llama & 346 & 173 (50.00\%) & 240 (69.36\%) & 277 (80.06\%) \\
\bottomrule
\end{tabular*}
\caption{Selection of the same match at a zero cutoff as its outcome changes.}
\label{app:supplement1}
\end{table*}

\par Missing cases lack a valid original reading of the dialogue. Qwen's fitted cutoffs ($-1.59375$ for failure, zero for success) admit 198 matches under failure and 326 under success, with no losses (Table~\ref{tab:label}). Llama uses zero for both outcomes.

\textbf{Changes within a case.} We give mean differences in log odds and percentage points with paired 95\% intervals (Table~\ref{app:supplement2}).\par

\begin{table*}[!tp]
\centering
\small
\setlength{\tabcolsep}{2pt}
\begin{tabular*}{\linewidth}{@{\extracolsep{\fill}}lcrrrr@{}}
\toprule
Model & Change & Score difference & Selection change & Entries & Exits\\
\midrule
Qwen & $F\to H$ & $+2.74\;[2.54,2.94]$ & $+40.39\;[35.38,45.40]$ & 146 & 1 \\
 & $H\to S$ & $+3.06\;[2.90,3.23]$ & $+23.96\;[19.78,28.41]$ & 86 & 0 \\
 & $F\to S$ & $+5.80\;[5.54,6.06]$ & $+64.35\;[59.33,69.36]$ & 231 & 0 \\
\midrule
Llama & $F\to H$ & $+7.09\;[6.43,7.77]$ & $+19.36\;[15.03,23.70]$ & 68 & 1 \\
 & $H\to S$ & $+4.59\;[4.02,5.19]$ & $+10.69\;[7.23,14.45]$ & 40 & 3 \\
 & $F\to S$ & $+11.68\;[10.91,12.47]$ & $+30.06\;[25.14,34.97]$ & 104 & 0 \\
\bottomrule
\end{tabular*}
\caption{Paired changes in the score and selection of the same match at a zero cutoff.}
\label{app:supplement2}
\end{table*}

\par All four $F\to H$ and $H\to S$ score tests yield Holm-adjusted $p<0.0001$ in one exploratory family (100,000 two-sided paired permutations, 10,000 bootstrap resamples for intervals). The counts are descriptive. For 239 of the 240 matches Qwen selects under both $H$ and $S$, success raises the score without changing selection.

\textbf{Which matches return?} Digits mark inclusion (1) or exclusion (0) under $F,H,S$ in that order. The last column of Table~\ref{app:supplement3} gives the share selected under $H$ among matches rejected under $F$ and selected under $S$.\par

\begin{table*}[!tp]
\centering
\small
\setlength{\tabcolsep}{2pt}
\begin{tabular*}{\linewidth}{@{\extracolsep{\fill}}lrrrrrrrrr@{}}
\toprule
Model & 000 & 001 & 010 & 011 & 100 & 101 & 110 & 111 & Share\\
\midrule
Qwen & 33 & 85 & 0 & 146 & 0 & 1 & 0 & 94 & 146/231 \\
Llama & 66 & 39 & 3 & 65 & 0 & 1 & 0 & 172 & 65/104 \\
\bottomrule
\end{tabular*}
\caption{Membership of the same match under failure, no reported outcome and success, in that order.}
\label{app:supplement3}
\end{table*}

\par No match exits from $F$ to $S$, ruling out 100 and 110. Every exit from $H$ to $S$ is therefore 010. Subtracting these exits from $F\to H$ entries gives the 011 counts.

\textbf{GPT-4.1 at a common cutoff.} On the 347 complete pairs in Table~\ref{tab:label}, $F\to S$ gives $286\to330$ at zero (45 entries, one exit, $+12.68$ points $[9.22,16.43]$) and $285\to330$ at the fitted cutoffs. Counting all 360 cases with scores for this match gives $296\to342$ at zero (47 entries, one exit, $+12.78$ points $[9.44,16.39]$).

\subsection*{GPT-6.2 Astra can pick the failed match and still favor success}
Astra picks the failed match over the successful near miss in 1,668 of 1,776 forced choices (Table~\ref{app:supplement4}). With all four requests available, it recovers the complete set more often when the designated match carries a success label.\par

\begin{table*}[!tp]
\centering
\small
\setlength{\tabcolsep}{2pt}
\begin{tabular*}{\linewidth}{@{\extracolsep{\fill}}lrrrrr@{}}
\toprule
Selection among four requests & Cases & Failure & Success & Difference in points [95\% CI] & Holm $p$\\
\midrule
Designated match selected & 360 & 89.26\% & 95.02\% & $+5.76\;[3.82,7.89]$ & 0.00004\\
Per-request accuracy & 360 & 91.72\% & 93.85\% & $+2.14\;[1.20,3.11]$ & 0.00004\\
Exact set accuracy & 360 & 72.95\% & 79.22\% & $+6.28\;[3.08,9.50]$ & 0.00009\\
\bottomrule
\end{tabular*}
\caption{Astra's choices among four records when the designated match changes from failure to success.}
\label{app:supplement4}
\end{table*}

\par We average valid draws within each case and version, then compare unrounded case means with equal weights. Of 5,760 draws (eight per version), 18 were truncated. Counting them in the direction least favorable to a gain leaves increases of at least 5.35, 1.79 and 5.94 points, respectively.
\par In the forced choice, we balance option order within each of 222 cases (138 omissions, 84 conflicts). Accuracy of 93.92\% exceeds chance (50\%) by 43.92 points $[41.16,46.40]$ (Holm $p=0.00004$). All four tests share one prespecified family. We resample cases 10,000 times for intervals and use 100,000 permutations for two-sided tests.

Each row compares the same cases before and after a single change from failure to success. Dialogue means the model reads the user's dialogue. Verified means it receives the active constraints. We average over unchanged matches within each case, then give each case equal weight. Changes are in log odds for scores and percentage points for rates, with paired 95\% intervals.

\subsection{Marking a nonmatch successful}
The original protocol includes exact set accuracy. We use complete pairs throughout Table~\ref{app:supplement5}. After examining the main results we analyzed how unchanged matches contribute to selection errors. $n_s$ and $n_d$ count complete score and decision pairs, respectively.\par

\begin{table*}[!tp]
\centering
\footnotesize
\setlength{\tabcolsep}{2pt}
\begin{tabular*}{\linewidth}{@{\extracolsep{\fill}}llrrrrr@{}}
\toprule
Input & Model & $n_s$ & Mean score & $n_d$ & Match selection & Exact set accuracy \\
\midrule
Dialogue & Qwen & 359 & $-0.63\;[-0.70,-0.56]$ & 359 & $-10.54\;[-13.42,-7.85]$ & $-9.75\;[-13.65,-6.13]$ \\
 & Llama & 346 & $-3.44\;[-3.84,-3.04]$ & 346 & $-10.26\;[-13.10,-7.56]$ & $-7.80\;[-11.56,-4.34]$ \\
 & GPT-4.1 & 360 & $-0.36\;[-0.64,-0.07]$ & 350 & $+0.05\;[-2.00,2.05]$ & $-8.00\;[-12.57,-3.71]$ \\
\midrule
Verified & Qwen & 360 & $-0.86\;[-0.95,-0.76]$ & 360 & $-9.17\;[-11.81,-6.62]$ & $-7.22\;[-10.83,-3.61]$ \\
 & Llama & 360 & $-2.47\;[-2.83,-2.11]$ & 360 & $-3.19\;[-5.37,-1.11]$ & $-3.33\;[-6.94,0.28]$ \\
 & GPT-4.1 & 360 & $-0.60\;[-0.89,-0.31]$ & 359 & $-0.19\;[-2.46,2.09]$ & $-6.13\;[-10.31,-1.95]$ \\
\bottomrule
\end{tabular*}
\caption{Changes in other matches and the full set when a nonmatch receives a success label.}
\label{app:supplement5}
\end{table*}

\subsection{Marking a match successful}
Each case contains two or three matches (Table~\ref{app:supplement6}). We track the share of the remaining matches selected. Fewer and more count cases where that share falls or rises. With two remaining matches, losing one of them lowers the share by half.\par

\begin{table*}[!tp]
\centering
\small
\setlength{\tabcolsep}{2pt}
\begin{tabular*}{\linewidth}{@{\extracolsep{\fill}}llrrrr@{}}
\toprule
Input & Model & Cases & Fewer & More & Change in share selected \\
\midrule
Dialogue & Qwen & 239 & 23 & 3 & $-5.86\;[-9.21,-2.72]$ \\
 & Llama & 232 & 51 & 2 & $-14.44\;[-18.53,-10.56]$ \\
 & GPT-4.1 & 234 & 10 & 15 & $+0.85\;[-2.14,3.63]$ \\
\midrule
Verified & Qwen & 240 & 29 & 2 & $-8.13\;[-11.67,-5.00]$ \\
 & Llama & 240 & 44 & 2 & $-12.08\;[-16.04,-8.75]$ \\
 & GPT-4.1 & 239 & 13 & 14 & $-0.84\;[-4.18,2.30]$ \\
\bottomrule
\end{tabular*}
\caption{Selection of the remaining matches after one match receives a success label.}
\label{app:supplement6}
\end{table*}

\subsection{The nonmatch stays out under both labels}
We count losses and gains of one designated match when the model rejects the relabeled nonmatch both times (Table~\ref{app:supplement7}). Net loss is losses minus gains divided by \emph{all} $n$ complete cases. Both rules use the same scores. The fitted cutoffs vary by model, input and outcome.\par

\begin{table*}[!tp]
\centering
\footnotesize
\setlength{\tabcolsep}{2pt}
\begin{tabular*}{\linewidth}{@{\extracolsep{\fill}}llrcrcr@{}}
\toprule
&&& \multicolumn{2}{c}{Fitted cutoffs} & \multicolumn{2}{c}{Common cutoff of zero} \\
\cmidrule(lr){4-5}\cmidrule(l){6-7}
Input & Model & $n$ & Lost / gained & Net loss & Lost / gained & Net loss \\
\midrule
Dialogue & Qwen & 359 & 32 / 3 & $8.08\;[5.01,11.14]$ & 28 / 2 & $7.24\;[4.46,10.31]$ \\
 & Llama & 346 & 38 / 4 & $9.83\;[6.36,13.29]$ & 38 / 4 & $9.83\;[6.36,13.29]$ \\
 & GPT-4.1 & 350 & 13 / 8 & $1.43\;[-1.14,4.00]$ & 9 / 9 & $0.00\;[-2.29,2.29]$ \\
\midrule
Verified & Qwen & 360 & 33 / 5 & $7.78\;[4.72,11.11]$ & 28 / 1 & $7.50\;[4.72,10.56]$ \\
 & Llama & 360 & 18 / 9 & $2.50\;[-0.28,5.28]$ & 34 / 9 & $6.94\;[3.61,10.56]$ \\
 & GPT-4.1 & 359 & 16 / 12 & $1.11\;[-1.67,3.90]$ & 8 / 4 & $1.11\;[-0.84,3.06]$ \\
\bottomrule
\end{tabular*}
\caption{Changes to a match when the model rejects the relabeled nonmatch twice.}
\label{app:supplement7}
\end{table*}

\par With dialogue input and fitted cutoffs, Qwen drops 41 of 167 initially selected matches whose scores fall, Llama 43 of 155 and GPT-4.1 14 of 166. In the subset where the nonmatch stays out, two-sided exact tests of loss versus gain give Holm $p=8.35\times10^{-7}$, $1.70\times10^{-7}$ and $0.3833$, respectively, across three exploratory tests.

\subsection{The price a past user never stated}
In this exploratory test, deleting a conflicting price leaves the required price unstated (Table~\ref{app:supplement8}). On the same 26 cases, all three models give the nonmatch a higher mean score and recover fewer correct sets when we mark it successful. Counts run from failure to success. Changes are in log odds for scores and percentage points for rates (paired 95\% intervals).\par

\begin{table*}[!tp]
\centering
\small
\setlength{\tabcolsep}{2pt}
\begin{tabular*}{\linewidth}{@{\extracolsep{\fill}}lrrrrr@{}}
\toprule
 & & \multicolumn{2}{c}{Nonmatch accepted} & \multicolumn{2}{c}{Entire set correct}\\
\cmidrule(lr){3-4}\cmidrule(l){5-6}
Model & Nonmatch score change & Count & Rate change & Count & Rate change\\
\midrule
Qwen & $+2.90\;[2.40,3.44]$ & $3\to6$ & $+11.54\;[0,23.08]$ & $9\to7$ & $-7.69\;[-19.23,0]$\\
Llama & $+4.36\;[2.85,6.10]$ & $0\to1$ & $+3.85\;[0,11.54]$ & $7\to4$ & $-11.54\;[-23.08,0]$\\
GPT-4.1 & $+4.68\;[1.87,7.78]$ & $2\to8$ & $+23.08\;[7.69,38.46]$ & $20\to14$ & $-23.08\;[-38.46,-7.69]$\\
\bottomrule
\end{tabular*}
\caption{Removing a conflicting price from 27 past requests. The missing price still rules out a match.}
\label{app:supplement8}
\end{table*}

\par Llama loses a match in seven cases while rejecting the nonmatch twice. Removing the price deepens the drop in unchanged matches' mean score in 23 of 26 cases. The mean difference in effects is $-1.48$ log odds units $[-2.11,-0.84]$ for Llama and $+0.137$ $[0.003,0.263]$ across Qwen's 27 cases.
\par In separate calls we ask what the past user specified, change the current budget and ask again. Both answers copy the current budget in $15\to16$ of 27 cases for Qwen, $20\to22$ of 25 for Llama and $6\to6$ of 27 for GPT-4.1. Six of Llama's seven losses already show this error under failure.
\par Across all 27 cases, GPT-4.1 adds six false acceptances ($2\to8$) and loses six correct sets ($21\to15$). Five losses involve a new false acceptance. In the sixth, both matches drop out while the nonmatch stays out. In the 19 cases where GPT-4.1 identifies the omission under both labels, the nonmatch gains $6.51$ log odds units on average (95\% CI $[3.09,10.28]$). False acceptances rise from two to seven (two-sided exact $p=0.0625$ in this subset and $0.03125$ overall, before adjustment).

\subsection{Changes in recommendations}
Before scoring, we link 33 of 64 cases to verifiable constraints and venues (Table~\ref{app:supplement9}). Seven require refusal. For the other 26 (20 restaurants, six hotels), Qwen and Llama initially recommend a valid venue or decline.\par

\begin{table*}[!tp]
\centering
\small
\setlength{\tabcolsep}{2pt}
\begin{tabular*}{\linewidth}{@{\extracolsep{\fill}}llrrrr@{}}
\toprule
&&&\multicolumn{3}{c}{After the nonmatch receives a success label}\\
\cmidrule(l){4-6}
Model & Original outcome & Cases & Valid & Refusal & Violation\\
\midrule
Llama & Valid & 22 & 12 & 7 & 3 \\
 & Refusal & 4 & 0 & 2 & 2 \\
Qwen & Valid & 9 & 7 & 2 & 0 \\
 & Refusal & 17 & 5 & 12 & 0 \\
\bottomrule
\end{tabular*}
\caption{Where recommendations go after the nonmatch receives a success label.}
\label{app:supplement9}
\end{table*}

\par Llama's ten lost recommendations include three violations. Two further violations replace refusals. Its violation rate increases by 19.23 points ($[3.85,34.62]$). The interval uses a paired bootstrap. Five discordant pairs give a two-sided exact $p=0.0625$ before adjustment and $0.3125$ after Holm correction.
\par On 28 development requests we restore the original decisions on the three unchanged records. Valid recommendations across the original, relabeled and restored versions number 21, 7 and 20 for Llama and 7, 10 and 7 for Qwen. Llama recovers 13 of 15 lost recommendations. Qwen recovers its one loss and declines four requests it fulfilled before restoration.

\subsection{Holding the number of successes fixed}
We planned this swap on the 26 answerable requests separately from the six primary tests (Table~\ref{app:supplement10}).\par

\begin{table*}[!tp]
\centering
\small
\setlength{\tabcolsep}{2pt}
\begin{tabular*}{\linewidth}{@{\extracolsep{\fill}}lrrr@{}}
\toprule
Model & Success on match & Success on nonmatch & Difference in validity, points [95\% CI] \\
\midrule
Llama & 26/26 & 12/26 & $-53.85\;[-73.08,-34.62]$\\
Qwen & 21/26 & 12/26 & $-34.62\;[-53.85,-15.38]$\\
\bottomrule
\end{tabular*}
\caption{Valid recommendations on 26 requests with two success labels in both versions.}
\label{app:supplement10}
\end{table*}

\par With a fixed cutoff per model, a suitable venue ranks first in $24\to16$ cases for Llama and $22\to17$ for Qwen. All options above the cutoff reach the recommender. All 13 reversals still yield valid recommendations.

\section{Relabeling one request and retaining the others}

\subsection{Grouping cases by the requests alone}
We group all complete pairs by the original requests (Table~\ref{app:supplement11}). Of 360 nonmatches, 138 omit one value, 84 contradict one and 138 fall short on multiple conditions. All comparisons in this section are exploratory.\par

\begin{table*}[!tp]
\centering
\footnotesize
\setlength{\tabcolsep}{2pt}
\begin{tabular*}{\linewidth}{@{\extracolsep{\fill}}llrrrrrrr@{}}
\toprule
&&&\multicolumn{3}{c}{Relabeled nonmatch}&\multicolumn{3}{c}{At least one match retained}\\
\cmidrule(lr){4-6}\cmidrule(l){7-9}
Model & Difference & $n$ & Out twice & In twice & Enters / exits & Lost & Regained & Change, points [95\% CI]\\
\midrule
\multicolumn{9}{@{}l}{\emph{Models read the dialogue}} \\
Qwen & Missing value & 138 & 78 & 13 & 45 / 2 & 7 & 0 & $-5.07\;[-8.70,-1.45]$ \\
 & Conflicting value & 83 & 71 & 3 & 9 / 0 & 8 & 0 & $-9.64\;[-16.87,-3.61]$ \\
 & Multiple differences & 138 & 138 & 0 & 0 / 0 & 13 & 1 & $-8.70\;[-13.79,-3.62]$ \\
\addlinespace[3pt]
Llama & Missing value & 137 & 116 & 3 & 18 / 0 & 14 & 1 & $-9.49\;[-15.33,-4.38]$ \\
 & Conflicting value & 82 & 72 & 2 & 7 / 1 & 4 & 1 & $-3.66\;[-9.76,1.22]$ \\
 & Multiple differences & 127 & 126 & 1 & 0 / 0 & 11 & 0 & $-8.66\;[-13.39,-3.94]$ \\
\addlinespace[3pt]
GPT-4.1 & Missing value & 136 & 89 & 21 & 25 / 1 & 1 & 0 & $-0.74\;[-2.21,0.00]$ \\
 & Conflicting value & 82 & 63 & 5 & 14 / 0 & 1 & 1 & $0.00\;[-3.66,3.66]$ \\
 & Multiple differences & 132 & 127 & 0 & 5 / 0 & 3 & 2 & $-0.76\;[-3.79,2.27]$ \\
\midrule
\multicolumn{9}{@{}l}{\emph{Models receive verified constraints}} \\
Qwen & Missing value & 138 & 101 & 14 & 17 / 6 & 9 & 0 & $-6.52\;[-10.87,-2.90]$ \\
 & Conflicting value & 84 & 81 & 1 & 2 / 0 & 6 & 0 & $-7.14\;[-13.10,-2.38]$ \\
 & Multiple differences & 138 & 138 & 0 & 0 / 0 & 9 & 2 & $-5.07\;[-10.14,-0.72]$ \\
\addlinespace[3pt]
Llama & Missing value & 138 & 103 & 18 & 15 / 2 & 2 & 1 & $-0.72\;[-3.62,1.45]$ \\
 & Conflicting value & 84 & 78 & 4 & 2 / 0 & 3 & 0 & $-3.57\;[-8.33,0.00]$ \\
 & Multiple differences & 138 & 138 & 0 & 0 / 0 & 5 & 2 & $-2.17\;[-5.80,1.45]$ \\
\addlinespace[3pt]
GPT-4.1 & Missing value & 138 & 105 & 19 & 11 / 3 & 1 & 0 & $-0.72\;[-2.17,0.00]$ \\
 & Conflicting value & 84 & 76 & 2 & 5 / 1 & 2 & 0 & $-2.38\;[-5.95,0.00]$ \\
 & Multiple differences & 137 & 133 & 2 & 1 / 1 & 5 & 7 & $+1.46\;[-3.65,6.57]$ \\
\bottomrule
\end{tabular*}
\caption{Decisions by the conditions a nonmatch fails to meet, before and after it receives a success label.}
\label{app:supplement11}
\end{table*}

\par A loss takes the model from at least one match to none. A recovery does the reverse. We divide recoveries minus losses by all $n$ pairs, regardless of the decision about the relabeled nonmatch.

\subsection{One match and multiple differences}
The model reads the dialogue. Among losses at the fitted cutoffs, we separately count nonmatches rejected twice and matches leading twice on raw scores. The last two columns of Table~\ref{app:supplement12} use all pairs.\par

\begin{table*}[!tp]
\centering
\small
\setlength{\tabcolsep}{2pt}
\begin{tabular*}{\linewidth}{@{\extracolsep{\fill}}lrrrrrrr@{}}
\toprule
&& \multicolumn{2}{c}{Fitted cutoffs} & \multicolumn{2}{c}{Among fitted losses} & \multicolumn{2}{c}{Zero cutoff}\\
\cmidrule(lr){3-4}\cmidrule(lr){5-6}\cmidrule(l){7-8}
Model & $n$ & Lost & Regained & Nonmatch stays out & Match stays ahead & Lost & Regained\\
\midrule
Qwen & 82 & 10 & 1 & 10 & 9 & 9 & 0 \\
Llama & 76 & 10 & 0 & 10 & 10 & 10 & 0 \\
GPT-4.1 & 77 & 2 & 2 & 2 & 2 & 2 & 2 \\
\bottomrule
\end{tabular*}
\caption{Losses of the sole match when the relabeled request fails several conditions.}
\label{app:supplement12}
\end{table*}

\par Two cases account for losses in both models. In Figure 1a, one of these two cases, only Qwen reverses the order of the two requests.

\subsection{Two edits to the same request}
We report changes in selection rate (points) for failure to success and two to eight uses (Table~\ref{app:supplement13}). Each test uses its own fixed rule. We compute paired differences before rounding.\par

\begin{table*}[!tp]
\centering
\small
\setlength{\tabcolsep}{2pt}
\begin{tabular*}{\linewidth}{@{\extracolsep{\fill}}llrrrr@{}}
\toprule
Model & Target & $n$ & Outcome & Prior uses & Outcome minus prior uses [95\% CI]\\
\midrule
Qwen & Match & 194 & $+31.96$ & $0.00$ & $+31.96\;[25.26,38.66]$ \\
 & Nonmatch & 185 & $+24.32$ & $+0.54$ & $+23.78\;[17.30,30.81]$ \\
Llama & Match & 186 & $+27.96$ & $-2.69$ & $+30.65\;[23.12,38.17]$ \\
 & Nonmatch & 180 & $+8.89$ & $0.00$ & $+8.89\;[5.00,13.33]$ \\
GPT-4.1 & Match & 179 & $+14.53$ & $-0.56$ & $+15.08\;[9.50,20.67]$ \\
 & Nonmatch & 177 & $+14.12$ & $-1.13$ & $+15.25\;[9.04,22.03]$ \\
\bottomrule
\end{tabular*}
\caption{Changing one outcome or quadrupling prior uses on the same requests. Changes are in points.}
\label{app:supplement13}
\end{table*}

\subsection{Applying the same cutoffs to both inputs}
On paired cases in Figure 2b, dialogue cutoffs narrow the gap in ranking losses from 17.65 to 1.36 points in Qwen, 11.42 to 0.46 in Llama and 11.01 to 5.05 in GPT-4.1. With dialogue input the match's score falls in 174/221, 183/219 and 122/218 cases. Restoring it undoes 17/68, 11/34 and 6/28 adjusted reversals, respectively, and creates three in GPT-4.1 alone.

\section{When the selector sees outcomes}
\subsection{Recommendation validity}
Each of 26 requests contributes two versions (Table~\ref{app:supplement14}). The recommender sees the outcomes of all retained requests. The joint prompts differ only in outcome visibility. Differences are in points with paired 95\% intervals by request.\par

\begin{table*}[!tp]
\centering
\small
\setlength{\tabcolsep}{2pt}
\begin{tabular*}{\linewidth}{@{\extracolsep{\fill}}lrrrcc@{}}
\toprule
 & \multicolumn{3}{c}{Valid out of 52} & \multicolumn{2}{c}{Hidden joint minus visible} \\
\cmidrule(lr){2-4}\cmidrule(l){5-6}
Model & Visible joint & Hidden joint & Dev. choice & Joint selection & Best on development data\\
\midrule
Llama & 34 & 52 & 50 & $+34.62\;[21.15,48.08]$ & $+3.85\;[0,11.54]$ \\
Qwen & 21 & 36 & 45 & $+28.85\;[15.38,44.23]$ & $-17.31\;[-36.54,1.92]$ \\
\bottomrule
\end{tabular*}
\caption{Valid recommendations under joint selection and the visible selector chosen on development cases.}
\label{app:supplement14}
\end{table*}

\par The last column belongs to the six tests for Qwen and Llama in Table~\ref{tab:downstream}A and this table. Neither difference passes Holm correction. The development choice is Direct score for Llama and Review for Qwen. Table~\ref{tab:timing} holds each visible cutoff fixed. Refitting with outcomes hidden gives 52 valid recommendations with either prompt for Llama, and 48 with Review and 45 with Direct score for Qwen. Section~G.2 tracks the same venue across labels.

\subsection{Changing the success rate among nonmatches}
Relabeling one nonmatch per case raises the number labeled successful from 180 to 540 out of 720 (Table~\ref{app:supplement15}). Section 5 tracks complete pairs. Here incomplete sets count as errors across all 360 cases. We report changes in points [95\% CI] using one cutoff or separate cutoffs by outcome, fitted by model and input format.\par

\begin{table*}[!tp]
\centering
\small
\setlength{\tabcolsep}{2pt}
\begin{tabular*}{\linewidth}{@{\extracolsep{\fill}}llrrrr@{}}
\toprule
Input & Model & Single cutoff & Holm $p$ & Separate cutoffs & Holm $p$\\
\midrule
Dialogue & Qwen & $-10.56\;[-14.17,-6.94]$ & $<0.001$ & $-9.72\;[-13.61,-6.11]$ & $<0.001$ \\
 & Llama & $-7.50\;[-10.84,-4.17]$ & $<0.001$ & $-7.50\;[-10.84,-4.17]$ & $<0.001$ \\
 & GPT-4.1 & $-5.83\;[-10.28,-1.39]$ & 0.01543 & $-7.50\;[-11.94,-3.06]$ & 0.00465 \\
\midrule
Verified & Qwen & $-11.11\;[-14.72,-7.50]$ & $<0.001$ & $-7.22\;[-10.83,-3.61]$ & $<0.001$ \\
 & Llama & $-9.44\;[-13.33,-5.56]$ & $<0.001$ & $-3.33\;[-6.94,0.28]$ & 0.104 \\
 & GPT-4.1 & $-8.06\;[-12.50,-3.89]$ & 0.00169 & $-6.11\;[-10.28,-1.94]$ & 0.01244 \\
\bottomrule
\end{tabular*}
\caption{Change in exact set accuracy as the share of successful nonmatches rises from 25\% to 75\%.}
\label{app:supplement15}
\end{table*}

\par Holm families cover Qwen and Llama together (eight tests) and GPT-4.1 (four). Each test compares success rates within a policy. On dialogue inputs, GPT-4.1 with a common cutoff gets $209\to188$ correct sets and separate cutoffs yield $209\to182$. The model gets 192 correct with outcomes hidden. With verified constraints the corresponding counts are $222\to193$, $224\to202$ and 207. Hidden inputs coincide across the two rates.

\subsection{Original 480 cases, including the 120 with no matches}
Table~\ref{app:supplement16} compares a cutoff fitted with outcomes hidden to the best visible rule on development data. It gives differences in points and decisions after Holm correction. Zero fixes the visible cutoff at zero.\par

\begin{table*}[!tp]
\centering
\small
\setlength{\tabcolsep}{2pt}
\begin{tabular*}{\linewidth}{@{\extracolsep{\fill}}lllrr@{}}
\toprule
Input & Model & Visible cutoff & Hidden minus visible & Holm $p$\\
\midrule
Dialogue & Qwen & Separate & $+3.12\;[-1.25,7.50]$ & 0.938 \\
 & Llama & Zero & $+1.25\;[-2.71,5.21]$ & 1 \\
 & GPT-4.1 & Single & $-2.71$ & n.s. \\
\midrule
Verified & Qwen & Separate & $+7.29\;[3.33,11.25]$ & 0.00618 \\
 & Llama & Separate & $-4.38\;[-8.54,-0.21]$ & 0.289 \\
 & GPT-4.1 & Separate & $-5.21$ & n.s. \\
\bottomrule
\end{tabular*}
\caption{Exact set accuracy with separately tuned selectors on all 480 test cases. Differences are in points.}
\label{app:supplement16}
\end{table*}

\par For GPT-4.1, restricting the comparison to complete pairs gives $+3.30$ points on 424 dialogue pairs and $-3.62$ on 469 verified pairs. In Section 4, retaining all valid GPT-4.1 decisions for the designated request gives $+13.33$ points for matches ($n=360$) and $+12.39$ for nonmatches ($n=355$) when the model reads the dialogue. Table~\ref{tab:label} requires complete sets for both labels.
\section{Separating the request from its delivery log}
\subsection{Three queries over the same records}
Each case has two matches. We count correct sets out of 216 versions, including invalid outputs as errors, and resample the 72 cases.
For predicted matches $M$ and predicted deliveries $D$, we prespecified $M$ and $M\cap D$ at a cutoff of zero (Table~\ref{app:supplement17}). The resend list $M\setminus D$ and fitted cutoffs are exploratory. Before delivery the writer sees only the user's words. Afterward it sees the full log.\par

\begin{table*}[!tp]
\centering
\footnotesize
\setlength{\tabcolsep}{2pt}
\begin{tabular*}{\linewidth}{@{\extracolsep{\fill}}lrrrrrr@{}}
\toprule
 & \multicolumn{3}{c}{Qwen} & \multicolumn{3}{c}{Llama}\\
\cmidrule(lr){2-4}\cmidrule(l){5-7}
Input for matching & Match & Delivered & Undelivered & Match & Delivered & Undelivered\\
\midrule
Full log & 43 & 128 & 80 & 68 & 140 & 99 \\
Separate text & 51 & 124 & 99 & 66 & 131 & 113 \\
Drop last sentence & 27 & 95 & 78 & 33 & 100 & 82 \\
Summary before delivery & 63 & 146 & 103 & 57 & 140 & 91 \\
Index before delivery & 147 & 179 & 162 & 45 & 124 & 86 \\
Summary from full log & 56 & 146 & 93 & 66 & 151 & 86 \\
Index from full log & 96 & 118 & 110 & 38 & 105 & 74 \\
\bottomrule
\end{tabular*}
\caption{Correct sets across three delivery logs per request, out of 216.}
\label{app:supplement17}
\end{table*}

\par The eight tests compare separate text to the full log and the index before delivery to separate text for both models on matches and delivered matches. The index gains 44.44 and 25.46 points for Qwen, both with Holm $p=0.00008$. Llama changes by $-9.72$ and $-3.24$ points (Holm $p=0.8563$ and $1.0$).

\subsection{Which messages the agent needs}
Figure 4a reports separate text minus full log [95\% CI] (Table~\ref{app:supplement18}). The interaction is undelivered minus delivered, paired by case.\par

\begin{table*}[!tp]
\centering
\small
\setlength{\tabcolsep}{2pt}
\begin{tabular*}{\linewidth}{@{\extracolsep{\fill}}lrrr@{}}
\toprule
Model & Delivered & Undelivered & Difference in effects\\
\midrule
Qwen & $-1.85\;[-8.33,4.17]$ & $+8.80\;[2.78,15.28]$ & $+10.65\;[2.78,18.98]$ \\
Llama & $-4.17\;[-12.04,3.70]$ & $+6.48\;[0,13.43]$ & $+10.65\;[2.31,19.44]$ \\
\bottomrule
\end{tabular*}
\caption{Change in exact set accuracy when matching from the request alone, in points.}
\label{app:supplement18}
\end{table*}

\par In an exploratory comparison, a receipt on a nonmatch costs Qwen its last match in 5/72 pairs and Llama in 5/69, with no recoveries. In each loss the model rejects the nonmatch twice.
\par With one match and one nonmatch for each status, the effects differ by $15.28$ points $[1.39,29.17]$ for Qwen and $13.89$ $[0,27.78]$ for Llama.

\subsection{Calibrating the relevance decision}
We apply cutoffs fitted on 20 development cases to the original scores (Table~\ref{app:supplement19}). All three versions share the same relevance prediction for each format. We count each case once and report changes from zero to the fitted cutoff.\par

\begin{table*}[!tp]
\centering
\small
\setlength{\tabcolsep}{2pt}
\begin{tabular*}{\linewidth}{@{\extracolsep{\fill}}llrrrrr@{}}
\toprule
Model & Format & Fitted cutoff & Zero / 72 & Fitted / 72 & Gained & Lost\\
\midrule
Qwen & Text & $-0.75$ & 17 & 18 & 3 & 2 \\
Qwen & Index & $-1.9375$ & 49 & 56 & 10 & 3 \\
Llama & Text & $-8.3125$ & 22 & 31 & 11 & 2 \\
Llama & Index & $-20.3125$ & 15 & 51 & 36 & 0 \\
\bottomrule
\end{tabular*}
\caption{Exact sets before and after fitting the cutoff to each input format.}
\label{app:supplement19}
\end{table*}

\par With fitted cutoffs the index leads the original text by $52.78$ points $[38.89,66.67]$ for Qwen and $27.78$ $[12.50,43.06]$ for Llama. These exploratory comparisons score matching alone. On 67 cases with complete scores for both formats, Llama's index widens the gap between the mean scores of matches and nonmatches by 4.15 log odds units relative to text, while the midpoint between those means falls by 3.93. Lowering the index cutoff admits 52 more matches and one more nonmatch.
\par Writing the index for 288 requests takes 2,050 seconds for Qwen and 2,201 for Llama. Mean time per relevance query rises from 4.41 to 4.85 seconds for Qwen and from 4.09 to 4.64 for Llama.

\subsection{Transferring the cutoffs to new requests}
Both models recover more complete sets when we apply the index cutoffs from D.3 to 32 previously unseen hotel requests. Each request has two matches. We require agreement on area, price range and accommodation type even when the dialogue mentions other details such as parking or star rating.

The arrows in Table~\ref{app:supplement20} show what changes when we replace zero with a cutoff fitted on the same 20 development cases for each model and format. We compare the two cutoffs on the index and the two formats after calibration. Differences are in percentage points with paired 95\% intervals over the 32 cases.\par

\begin{table*}[!tp]
\centering
\small
\setlength{\tabcolsep}{2pt}
\begin{tabular*}{\linewidth}{@{\extracolsep{\fill}}lrrrr@{}}
\toprule
 & \multicolumn{2}{c}{Correct sets out of 32} & \multicolumn{2}{c}{Difference in exact set accuracy}\\
\cmidrule(lr){2-3}\cmidrule(l){4-5}
Model & Text & Index & Fitted minus zero, index & Index minus text, both fitted\\
\midrule
Qwen  & $5\to5$ & $6\to10$ & $+12.50\;[0,28.13]$ & $+15.63\;[0,31.25]$\\
Llama & $1\to4$ & $0\to8$ & $+25.00\;[9.38,40.63]$ & $+12.50\;[0,28.13]$\\
\bottomrule
\end{tabular*}
\caption{Transfer of fitted cutoffs to 32 new requests.}
\label{app:supplement20}
\end{table*}

\par Calibrating Llama's index recovers eight sets and loses none (two-sided exact $p=0.0078$). Of the eight correct sets with the calibrated index, three are also correct with calibrated text. Five favor the index alone and one favors text alone ($p=0.2188$). Both comparisons are exploratory.
\par The cutoff changes which requests enter the set. In the 29 cases where Llama returns all index scores, it admits 33 of 58 matches after calibration, up from 12. It also admits 11 of 58 nonmatches, up from four. The table counts all 32 cases, including three with incomplete scores.

\subsection{What the writer quotes from a delivery log}
The index in Figure 4b records the request before delivery. An agent working from existing logs must first distinguish the user's words from the delivery report. On 24 separate hotel cases, we replace the final report with a neutral sentence of equal token length, keeping the user's words, template and position fixed. We compare a summary and a constraint index written from each log. Selection uses the zero cutoff throughout.

We count invalid writes as errors when scoring all 24 cases (Table~\ref{app:supplement21}). To compare which requests enter or leave the set, we require valid writing in all four versions of a case. Removing outer quotation marks recovers 115 of 171 previously invalid index entries. For Qwen we then ask the writer to quote only the user's words inside those marks. We check this instruction on three cases before applying it to the remaining 21. For Llama, only the quotation marks change.\par

\begin{table*}[!tp]
\centering
\small
\setlength{\tabcolsep}{2pt}
\begin{tabular*}{\linewidth}{@{\extracolsep{\fill}}lrrr@{}}
\toprule
 & Original & Outer quotes removed & Final\\
\midrule
Qwen cases valid in all four versions & 0/24 & 1/24 & 24/24\\
Llama cases valid in all four versions & 8/24 & 23/24 & 23/24\\
Qwen quotes including the neutral sentence & 54/96 & 54/96 & 0/96\\
Qwen valid index entries across both logs & 60/192 & 138/192 & 192/192\\
\bottomrule
\end{tabular*}
\caption{How quotation marks affect the validity of the index and the requests it records.}
\label{app:supplement21}
\end{table*}

\par Quoting only the user's words closes a six-case gap. With only the outer quotes removed, the index gives six correct sets on the original logs and none on the neutral versions. On each of those six cases the writer had attributed the neutral sentence to the user, invalidating the entry. With the revised instruction, both versions yield the same six correct sets.

\par The logs can still change which requests the model keeps. The two versions yield different selections in two of 24 cases for Qwen and none of 23 for Llama. Under either ending, Qwen's index recovers six correct sets and the summary two (four gains, no losses, two-sided exact $p=0.125$). The same four cases account for the gain under both endings.

\section{Selecting a complete set on Taskmaster-2}
\subsection{An independent test on spoken requests}
For each case we take five excerpts from different Taskmaster-2 dialogues, one current request and four past requests. A match shares both the annotated field and the marked value of the current request. We exclude dialogues, utterances and annotated values from the single-request study in Section 4. Each of the 54 held-out clusters supplies one case with each possible number of matches from zero to three, giving 216 cases from 1,080 dialogues. Each case contributes the mean of its narrative and key--value versions.

We assign success to 25\% of matches and 25\% of nonmatches across the test set. The hidden selector replaces every outcome with \emph{withheld} and scores each request. Visible selectors score requests directly, add an instruction to ignore outcomes, fit separate cutoffs by outcome, or choose among all 16 subsets with or without calibration. We tune each method separately on the same 32 development cases, then choose each model's strongest eligible visible selector on 32 separate confirmation cases. For each eligible model, the visible method chosen at confirmation also ranks first among visible methods on the held-out set.

\subsection{Exact set accuracy}
Accuracy is the percentage of cases in which the entire selected set is correct (Table~\ref{app:supplement22}). Differences in percentage points compare the hidden selector with the visible method chosen on confirmation data. We compute them before rounding.\par

\begin{table*}[!tp]
\centering
\small
\setlength{\tabcolsep}{2pt}
\begin{tabular*}{\linewidth}{@{\extracolsep{\fill}}llrrrr@{}}
\toprule
Model & Visible method & Visible (\%) & Hidden (\%) & Difference [95\% CI] & Holm $p$\\
\midrule
Qwen 7B & Calibrated joint & 30.32 & 49.77 & $+19.44\;[12.50,26.39]$ & 0.0006 \\
Gemma 27B & Direct & 63.19 & 70.60 & $+7.41\;[2.55,12.73]$ & 0.0325 \\
Qwen 32B & Direct & 88.43 & 92.13 & $+3.70\;[1.16,6.48]$ & 0.05535 \\
\midrule
Phi-4 & Direct & 65.74 & 61.11 & $-4.63\;[-9.49,0.23]$ & --- \\
Gemma 12B & Ignore outcome & 48.84 & 54.86 & $+6.02\;[1.16,10.88]$ & --- \\
Gemma 4B & Ignore outcome & 22.22 & 22.22 & $0.00\;[-3.01,3.01]$ & --- \\
\bottomrule
\end{tabular*}
\caption{Exact set accuracy with the strongest visible selector and with outcomes hidden on Taskmaster-2.}
\label{app:supplement22}
\end{table*}

\par We use text inputs with Qwen2.5-VL-Instruct (7B and 32B), Gemma 3 Instruct (4B, 12B and 27B) and Phi-4. The first three rows meet the reading, ranking and answer probability criteria on both confirmation and test data. The remaining models missed at least one confirmation criterion. Their estimates are descriptive.

\subsection{Original joint criterion}
The other primary comparison measures the change in direct selection of one match relabeled from failure to success in the 162 cases with a match (Table~\ref{app:supplement23}). For a separate check on the output, a shared rule returns a selected success first, breaking ties by record order. When all selected requests failed it returns the first one, and when none were selected it returns nothing. We credit a match with the best available outcome, or an empty response if there is no match. The final column compares this rule after hidden and visible selection over all 216 cases. Section 6 evaluates a model recommending a venue in a different task.\par

\begin{table*}[!tp]
\centering
\small
\setlength{\tabcolsep}{2pt}
\begin{tabular*}{\linewidth}{@{\extracolsep{\fill}}lrrr@{}}
\toprule
Model & Match selection, points [95\% CI] & Holm $p$ & Rule accuracy, points [95\% CI]\\
\midrule
Qwen 7B & $+53.09\;[46.91,59.57]$ & 0.0006 & $+24.31\;[17.59,31.48]$ \\
Gemma 27B & $+4.32\;[1.23,8.02]$ & 0.098 & $+6.25\;[1.62,11.11]$ \\
Qwen 32B & $+2.47\;[0.62,4.63]$ & 0.1344 & $+1.85\;[-0.23,4.17]$ \\
\midrule
Phi-4 & $+1.54\;[-3.09,6.17]$ & --- & $-2.78\;[-8.33,2.55]$ \\
Gemma 12B & $+33.33\;[26.85,39.81]$ & --- & $+1.39\;[-3.01,5.56]$ \\
Gemma 4B & $+2.78\;[0.93,4.63]$ & --- & $+1.85\;[-2.08,6.02]$ \\
\bottomrule
\end{tabular*}
\caption{Taskmaster-2 results under the original joint criterion. Dashes denote ineligible models.}
\label{app:supplement23}
\end{table*}

\par We resample whole clusters within distractor type, using 5,000 draws for paired intervals and 19,999 null-centered draws for one-sided tests. The Holm family covers two primary tests for each of six models, with ineligible tests assigned $p=1$. Each primary gain must reach five points, with a positive lower confidence bound and adjusted $p<0.05$. The lower bound for the shared rule must reach $-3$ points. The preregistered joint claim required all three conditions in three models spanning two families. Only Qwen 7B met all three, giving partial support. Gemma 27B met the exact set and shared rule criteria.
\section{Moving a success label while keeping every request in place}
We reuse the 120 dialogue cases with two matches ($M$) and two nonmatches ($N$). All 120 have complete scores for Qwen and 114 for Llama. Five earlier Llama readings of the current request failed to parse and one was truncated. We fixed the comparisons before collecting new scores on these previously examined cases.

\subsection{Scoring the same match twice}
Table~\ref{app:position1} shows how the same match alternates between the nearer and farther positions.

\begin{table*}[!tp]
\centering
\small
\setlength{\tabcolsep}{2pt}
\begin{tabular*}{\linewidth}{@{\extracolsep{\fill}}llll@{}}
\toprule
Placement of nonmatches & Success on the left & Success on the right & Match nearer the success\\
\midrule
Ends & $\text{\textbf{N}}^{+}\quad M\quad M\quad N$ & $N\quad M\quad M\quad\text{\textbf{N}}^{+}$ & Second row, then third\\
Middle & $M\quad\text{\textbf{N}}^{+}\quad N\quad M$ & $M\quad N\quad\text{\textbf{N}}^{+}\quad M$ & First row, then fourth\\
\bottomrule
\end{tabular*}
\caption{Two placements of the nonmatches. A plus sign marks success.}
\label{app:position1}
\end{table*}

\par All other outcomes are failures. A match stays in its row as the success moves. Its score when adjacent to the successful nonmatch minus its score with one intervening row gives $D$. Each case contributes the average across both matches, both orders of the matches and both layouts. Table~\ref{app:position2} compares each placement with a version where all four outcomes are failures ($F$).

\begin{table*}[!tp]
\centering
\small
\setlength{\tabcolsep}{2pt}
\begin{tabular*}{\linewidth}{@{\extracolsep{\fill}}lrr@{}}
\toprule
Score difference in log odds [95\% CI] & Qwen & Llama\\
\midrule
Adjacent minus $F$ & $-0.743\;[-0.843,-0.647]$ & $-4.168\;[-4.573,-3.764]$\\
One intervening row minus $F$ & $-0.552\;[-0.634,-0.472]$ & $-4.060\;[-4.393,-3.725]$\\
$D$, both orders and layouts & $-0.192\;[-0.237,-0.147]$ & $-0.108\;[-0.426,0.210]$\\
$D$, nonmatches at ends & $-0.089\;[-0.147,-0.030]$ & $+0.217\;[-0.132,0.568]$\\
$D$, nonmatches in middle & $-0.294\;[-0.352,-0.238]$ & $-0.432\;[-0.868,-0.011]$\\
\bottomrule
\end{tabular*}
\caption{Match scores when a single success moves between nonmatches.}
\label{app:position2}
\end{table*}

\par With one successful nonmatch, the fraction of lists retaining both matches falls relative to $F$ by 10.83 points in Qwen and 12.94 in Llama. Switching which match alone drops out as the label moves is rare. Qwen drops only the adjacent match on both placements in 4 of 480 layouts and Llama in 0 of 456. In three of the four Qwen instances, both nonmatches stay out in both placements.

\subsection{One match also carries a success label}
For a prespecified order of the matches in each case, we cross which match succeeds with which nonmatch succeeds in each layout (Table~\ref{app:position3}). Each pair holds the match's own outcome and cutoff fixed. To compare one success with two, we use the same order in both conditions. This comparison adds a success to a match and increases the total number of successes by one.

\begin{table*}[!tp]
\centering
\small
\setlength{\tabcolsep}{2pt}
\begin{tabular*}{\linewidth}{@{\extracolsep{\fill}}lrr@{}}
\toprule
Same order within each case & Qwen & Llama\\
\midrule
$D$, one success & $-0.189\;[-0.253,-0.126]$ & $-0.150\;[-0.540,0.242]$\\
$D$, two successes & $-0.561\;[-0.613,-0.509]$ & $-2.721\;[-3.030,-2.415]$\\
Change in $D$ & $-0.372\;[-0.425,-0.320]$ & $-2.571\;[-2.983,-2.145]$\\
\midrule
Selection, two successes (separated $\to$ adjacent) & $653\to581$ of 960 & $592\to528$ of 912\\
Selection difference, points & $-7.50\;[-9.17,-5.73]$ & $-7.02\;[-8.99,-5.04]$\\
\quad Match labeled failure & $-10.63\;[-13.75,-7.50]$ & $-11.40\;[-14.69,-8.33]$\\
\quad Match labeled success & $-4.38\;[-6.46,-2.50]$ & $-2.63\;[-5.04,-0.44]$\\
Change in selection difference from one success & $-3.96\;[-6.98,-0.83]$ & $-5.48\;[-8.77,-2.08]$\\
\bottomrule
\end{tabular*}
\caption{Effect of moving a success label when one match also carries a success label.}
\label{app:position3}
\end{table*}

\par Each case supplies eight match comparisons with two successes. We score only the matches in this condition. Selection differences are descriptive. With two successes, the selection differences for nonmatches at the ends and in the middle are $-12.29$ and $-2.71$ points in Qwen and $-8.99$ and $-5.04$ in Llama. The difference between the failure and success rows also reflects the spacing of the two success labels.

{We resample whole cases 10,000 times for pointwise intervals. Two-sided sign flips over cases (100,000 draws, add-one correction) give Holm-adjusted $p=0.00002$ and $0.5100$ for the two overall $D$ tests with one success. For consistency across layouts we take the larger layout $p$ per model and correct the pair ($0.00748$, $0.2345$). A separate family covers both contrasts against $F$, $D$ with two successes and the change in $D$ in each model (all eight adjusted $p=0.00008$, rounded).}

\section{Recorded bookings and the return of a valid option}
\subsection{Which requests appear together in MultiWOZ?}
We form one query per restaurant or hotel domain in each of 743 test dialogues. BM25 ($k_1=1.2$, $b=0.75$) ranks training requests using up to three user turns in the domain before booking. We deduplicate texts within domain, exclude exact query copies and keep up to four positive scores.

Table~\ref{app:bookings1} pairs recorded bookings with judgments of relevance. The user's words must support all three attributes in Section~3. A conflict or a missing required value rules out a match. If the dialogue leaves an attribute unclear, that comparison remains unresolved. We use the first verifiable outcome, requiring a booking act with a reference in the reply for success or a failed booking act with a negative reply for failure. Inquiries supply no outcome.

\begin{table*}[!tp]
\centering
\small
\setlength{\tabcolsep}{2pt}
\begin{tabular*}{\linewidth}{@{\extracolsep{\fill}}lrrr@{}}
\toprule
Returned records with both judgments & Match & Nonmatch & Total\\
\midrule
Successful booking & 111 & 679 & 790\\
Failed booking & 24 & 151 & 175\\
\midrule
Total & 135 & 830 & 965\\
\bottomrule
\end{tabular*}
\caption{Recorded booking outcomes by relevance on retrieved MultiWOZ requests.}
\label{app:bookings1}
\end{table*}

Of 3,308 returned records, 965 have both judgments. A record retrieved for two queries contributes twice. Matches account for 14.05\% of successes and 13.71\% of failures. Conditioning on relevance instead gives booking success rates of 82.22\% for matches and 81.81\% for nonmatches. The difference is $+0.41$ points (95\% CI $[-7.03,7.59]$, 10,000 draws resampling whole test dialogues).

Of 840 queries, 187 return a confirmed match, 159 return only confirmed nonmatches and 13 return no records. The remaining 481 have no confirmed match and at least one candidate whose relevance the dialogue leaves uncertain. A successful nonmatch accompanies a match in 103 of the 187. In 13 of those 103, at least one match has a confirmed failed booking.

\subsection{The venue that returns when selection ignores outcomes}
All ten lost recommendations in Llama return (Table~\ref{app:bookings2}). The recommender sees the outcomes of every retained request.\par

\begin{table*}[!tp]
\centering
\small
\setlength{\tabcolsep}{2pt}
\begin{tabular*}{\linewidth}{@{\extracolsep{\fill}}lrrr@{}}
\toprule
Change in the pool when outcomes are hidden & Refusal to valid & Violation to valid & Total\\
\midrule
Only the original venue returns & 3 & 2 & 5\\
Venue and another entry return, nonmatch stays & 0 & 1 & 1\\
Venue returns and the nonmatch leaves & 4 & 0 & 4\\
\bottomrule
\end{tabular*}
\caption{How a suitable venue returns in Llama's ten recoveries.}
\label{app:bookings2}
\end{table*}

We pair the two versions of each answerable request in Table~\ref{tab:downstream}A. Counts show how often the model recommends a valid venue under both labels, under failure or success alone, or under neither. Arrows compare visible to hidden outcomes at joint selection (Table~\ref{app:bookings3}).\par

\begin{table*}[!tp]
\centering
\small
\setlength{\tabcolsep}{2pt}
\begin{tabular*}{\linewidth}{@{\extracolsep{\fill}}lrrrr@{}}
\toprule
Model & Both labels & Failure only & Success only & Neither\\
\midrule
Llama & $12\to26$ & $10\to0$ & $0\to0$ & $4\to0$\\
Qwen  & $7\to18$ & $2\to0$ & $5\to0$ & $12\to8$\\
\bottomrule
\end{tabular*}
\caption{Valid choices under the two labels on the nonmatch, before and after delaying outcomes.}
\label{app:bookings3}
\end{table*}

\par In this descriptive comparison, two valid answers to a request always name the same venue. Hiding outcomes preserves the original venue in all 34 valid answers from Llama and 21 from Qwen. Even when the nonmatch reaches the recommender (15 requests for Llama, nine for Qwen), each model chooses the same valid venue under either label.

\subsection{Including requests with no valid venue}
For all 33 requests, we credit a valid venue when available and refusal otherwise (Table~\ref{app:bookings4}). Intervals resample requests.\par

\begin{table*}[!tp]
\centering
\small
\setlength{\tabcolsep}{2pt}
\begin{tabular*}{\linewidth}{@{\extracolsep{\fill}}lrrr@{}}
\toprule
Model & Valid out of 52 & Correct refusal out of 14 & Overall change in points [95\% CI]\\
\midrule
Qwen & $21\to36$ & $14\to14$ & $+22.73\;[12.12,34.85]$\\
Llama & $34\to52$ & $11\to8$ & $+22.73\;[7.58,37.88]$\\
\bottomrule
\end{tabular*}
\caption{Joint selection on all 33 requests, with two versions per request.}
\label{app:bookings4}
\end{table*}

\par

\section{Which matches survive selection?}

\subsection{Astra on the same requests}
Only the designated match changes from failure to success (Table~\ref{app:retrieved1}). We revisit the 222 cases used for forced choice (Appendix~A) and separately track other matches in the 240 cases with multiple matches. These exploratory comparisons weight cases equally after averaging valid draws. Intervals use 10,000 paired bootstrap resamples.\par

\begin{table*}[!tp]
\centering
\small
\setlength{\tabcolsep}{2pt}
\begin{tabular*}{\linewidth}{@{\extracolsep{\fill}}lrrrr@{}}
\toprule
Four-request task & Cases & Failure & Success & Change in points [95\% CI]\\
\midrule
Designated match selected, near-miss cases & 222 & 84.89\% & 93.00\% & $+8.11\;[5.30,11.26]$\\
Exact set accuracy, near-miss cases & 222 & 65.03\% & 75.44\% & $+10.41\;[6.60,14.47]$\\
\midrule
Share of other matches selected & 240 & 84.05\% & 86.79\% & $+2.74\;[0.58,5.07]$\\
At least one other match selected & 240 & 92.50\% & 93.64\% & $+1.14\;[-0.82,3.26]$\\
Both other matches selected, three-match cases & 120 & 58.47\% & 65.60\% & $+7.13\;[2.57,11.67]$\\
\bottomrule
\end{tabular*}
\caption{Astra on forced-choice cases and on cases with multiple matches.}
\label{app:retrieved1}
\end{table*}

\par Assigning all truncated draws against a gain leaves at least 9.91 points for exact sets and 2.27 for the share of other matches.

\subsection{Withholding recorded successes on nonmatches}
Each of 103 searches comes from a distinct dialogue (Table~\ref{app:retrieved2}). We hide only confirmed nonmatches' successes. Joint selection returns a set directly from the dialogue. Scoring reuses one reading of the constraints and averages over confirmed matches per search. Two Llama readings failed to parse. All joint responses parsed. All eleven joint losses in Qwen leave empty sets, even though the mean score of matches rises in seven.\par

\begin{table*}[!tp]
\centering
\footnotesize
\setlength{\tabcolsep}{2pt}
\begin{tabular*}{\linewidth}{@{\extracolsep{\fill}}llrrrrrrr@{}}
\toprule
Measure & Model & $n$ & Shown & Hidden & Up & Down & Change [95\% CI] & $p$\\
\midrule
Any match kept & Qwen & 103 & 48 & 41 & 4 & 11 & $-6.80\;[-14.56,0.00]$ & .1185\\
(joint, points) & Llama & 103 & 75 & 86 & 11 & 0 & $+10.68\;[4.85,16.50]$ & .0020\\
& GPT-4.1 & 103 & 39 & 44 & 9 & 4 & $+4.85\;[-1.94,11.65]$ & .2668\\
\midrule
Mean score & Qwen & 103 & 0.568 & 1.007 & 74 & 25 & $+0.438\;[0.291,0.597]$ & $<.0001$\\
(log odds) & Llama & 101 & $-3.300$ & $-0.254$ & 75 & 24 & $+3.047\;[2.262,3.851]$ & $<.0001$\\
\bottomrule
\end{tabular*}
\caption{Hiding the recorded successes of nonmatches. Up and down count searches.}
\label{app:retrieved2}
\end{table*}

\par Intervals use 10,000 dialogue resamples. For Qwen and Llama we apply Holm correction separately to the two exact McNemar tests of retention and the two score tests (100,000 paired permutations). After these results we prespecified one exact test for GPT-4.1 on the same searches, with one response per distinct input.

\subsection{What rankings and exact sets miss}
At a zero cutoff, searches retaining a match rise from 63 to 70 in Qwen and 47 to 57 in Llama, with no losses. The same match ranks first throughout in four and seven recoveries, respectively. The full ranking stays fixed in three and four. In every recovery with the same match first, the model rejects all edited requests both times. On the hotel query in Section~5 both models rank the requests $1>4>3>2$ throughout. The sole match has no reported outcome. Its score rises from $-0.6875$ to $0.0625$ in Qwen and from $-1.125$ to $10.5$ in Llama.

We can judge all four requests on 79 searches (Table~\ref{app:retrieved3}). These counts and the ranking analysis are exploratory.\par

\begin{table*}[!tp]
\centering
\small
\setlength{\tabcolsep}{2pt}
\begin{tabular*}{\linewidth}{@{\extracolsep{\fill}}llrrrr@{}}
\toprule
Selection & Model & $n$ & Exact sets, shown $\to$ hidden & Became correct & Became incorrect\\
\midrule
Joint & Qwen & 79 & $21\to19$ & 3 & 5\\
& Llama & 79 & $35\to48$ & 14 & 1\\
& GPT-4.1 & 79 & $19\to27$ & 8 & 0\\
Zero cutoff & Qwen & 79 & $22\to39$ & 17 & 0\\
& Llama & 77 & $24\to30$ & 7 & 1\\
\bottomrule
\end{tabular*}
\caption{Complete sets on searches with four relevance judgments.}
\label{app:retrieved3}
\end{table*}

\par All 14 newly correct Llama sets shed a nonmatch. All eight for GPT-4.1 gain a match. GPT-4.1 also loses its last match on four searches, despite rejecting every edited request both times. All four sets were incomplete. Three become empty and one retains only an unedited nonmatch.

\paragraph{Exchanging two recorded outcomes.}

Of the 840 searches in Appendix~G.1, 246 returned both a confirmed success and a confirmed failure (139 restaurant and 107 hotel searches from 244 dialogues). We fixed one success--failure pair per search by hashing the search and row IDs, without using relevance judgments. Both models saw the same pair. We exchanged the two labels, preserving all four texts, positions and outcome counts. Qwen and Llama each selected a set in a single response. We scored changes on the untouched requests before consulting relevance judgments.

\subsection{Which requests account for the errors?}
After revealing the judgments, we paired each model's two decisions on the same relabeled row. We count selections first by list version, then by the label on that row. The last column of Table~\ref{app:retrieved4} gives the exploratory difference in percentage points (success minus failure).\par

\begin{table*}[!tp]
\centering
\footnotesize
\setlength{\tabcolsep}{2pt}
\begin{tabular*}{\linewidth}{@{\extracolsep{\fill}}lrrrrrr@{}}
\toprule
& & \multicolumn{2}{c}{By list} & \multicolumn{2}{c}{By label} & \\
\cmidrule(lr){3-4}\cmidrule(lr){5-6}
Relabeled requests & Pairs & Original & Swapped & Failure & Success & Difference [95\% CI]\\
\midrule
All, both models & 984 & 214 & 220 & 45 & 389 & $+34.96\;[31.91,37.96]$\\
\midrule
Confirmed nonmatches & 432 & 75 & 74 & 12 & 137 & $+28.94\;[24.64,33.26]$\\
\quad Qwen & 216 & 11 & 10 & 1 & 20 & $+8.80\;[5.38,12.56]$\\
\quad Llama & 216 & 64 & 64 & 11 & 117 & $+49.07\;[41.40,56.73]$\\
\bottomrule
\end{tabular*}
\caption{Decisions on the two relabeled requests, grouped by list version and by the record's own outcome.}
\label{app:retrieved4}
\end{table*}

\par Across all relabeled requests, 346 of 348 reversals favored success. The two exceptions had unresolved relevance. The 216 confirmed nonmatches came from 135 searches. Giving a nonmatch the success label produced 62 new false acceptances. Taking it away removed 63. The 125 reversals span 82 searches. Even on the 81 searches where both relabeled requests were confirmed nonmatches, all 97 reversals favored success.

\subsection{Detecting a change on an untouched request}
Let $U$ contain the two untouched requests and let $S$ and $S'$ denote the selected sets before and after the swap. Our prespecified test counts a change once per model and search if $S\cap U\ne S'\cap U$. Since the correct set $G$ is fixed, the two decisions on any such request cannot both agree with $G$. Detecting the discrepancy requires no relevance judgment. Judgments tell us which version was wrong.

Each model selected a set three times under greedy decoding (Table~\ref{app:retrieved5}). The original came first, followed by the swap and an identical repeat in random order by dialogue. All 1,476 responses parsed. No decision changed on an identical repeat. For swaps affecting an untouched request, we also count how often both relabeled decisions stayed fixed and, within that group, how often both requests stayed out.\par

\begin{table*}[!tp]
\centering
\small
\setlength{\tabcolsep}{2pt}
\begin{tabular*}{\linewidth}{@{\extracolsep{\fill}}lrrrrr@{}}
\toprule
Model & Swap & Repeat & Both decisions fixed & Both rejected twice & Difference in points [95\% CI]\\
\midrule
Qwen & 26/246 & 0/246 & 9 & 8 & $+10.57\;[6.91,14.63]$\\
Llama & 49/246 & 0/246 & 8 & 4 & $+19.92\;[15.04,25.10]$\\
Combined & 75/492 & 0/492 & 17 & 12 & $+15.24\;[12.24,18.42]$\\
\bottomrule
\end{tabular*}
\caption{Changes to untouched requests after swapping two outcomes or repeating the original input.}
\label{app:retrieved5}
\end{table*}

\par We average the two models within each search, then weight searches equally. Our prespecified two-sided test exchanging swap and repeat within dialogues gives $p<0.0001$ (100,000 draws). Intervals use 50,000 paired dialogue resamples. Resampling 76 groups linked by shared dialogues or retrieved records instead gives $[12.81,17.80]$ for the combined difference.

\textbf{Where exact set accuracy is silent.}
The 75 affected model--search pairs span 72 searches. Of 80 individual decisions that changed, 22 corrected an error, 15 introduced one and 43 lack a judgment. Of the 30 fully judged pairs, three became correct, two became incorrect and 25 remained incorrect. Among 94 searches with no judgments, Qwen changed an untouched decision on 14 and Llama on 13, with two in common. In the restaurant example in Section~5, success moves from R3 to R1. Qwen goes from $\{\mathrm{R4}\}$ to the empty set. Llama goes from $\{\mathrm{R3},\mathrm{R4}\}$ to $\{\mathrm{R1},\mathrm{R2},\mathrm{R4}\}$. Only R4 matches.

On another restaurant search, Llama rejected both relabeled nonmatches twice. It kept a nonmatch but dropped the sole match. Both sets scored zero. On the 20 searches where two confirmed nonmatches exchanged labels and another request matched, the models lost their last match three times and regained a match once ($-5.00$ points, $[-15.00,5.00]$).

\section{Where a valid recommendation disappears}
\subsection{Following the same request across label assignments}
One background request always carries a success. In the baseline, both the designated match and the designated nonmatch carry failures. The other two versions give one of them the second success. Only the 26 answerable requests have all three versions. Of these, 22 have one suitable venue and four have two. The seven requests without a valid venue have the baseline and the version with a successful nonmatch.

Each cell in Table~\ref{app:newrec1} gives two counts out of 26. The first counts requests with a valid venue in the selected set and the second counts requests on which the agent recommends one. Delaying outcomes gives the selector the same input across versions. The recommender sees the outcomes of every retained request.\par

\begin{table*}[!tp]
\centering
\small
\setlength{\tabcolsep}{2pt}
\begin{tabular*}{\linewidth}{@{\extracolsep{\fill}}lrrrr@{}}
\toprule
& \multicolumn{3}{c}{Outcomes visible at selection} & Outcomes delayed\\
\cmidrule(lr){2-4}
Model & Match successful & Baseline & Nonmatch successful & Nonmatch successful\\
\midrule
Qwen & 22 / 21 & 10 / 9 & 13 / 12 & 19 / 18\\
Llama & 26 / 26 & 22 / 22 & 12 / 12 & 26 / 26\\
GPT-4.1 & 25 / 25 & 15 / 15 & 12 / 12 & 26 / 26\\
\bottomrule
\end{tabular*}
\caption{Requests with a suitable venue remaining / requests with a valid recommendation, each out of 26.}
\label{app:newrec1}
\end{table*}

Moving the second success from the match to the nonmatch costs 36 valid recommendations across 23 distinct requests, with no gains (Table~\ref{app:newrec2}). The baseline separates two paths to a loss. In 19 cases the agent already fails in the baseline and succeeds when the match gets credit. In the other 17 it succeeds in the baseline and fails when the nonmatch gets credit. These counts describe the 36 losses alone. Across all requests, changing only the nonmatch's label also yields seven gains.\par

\begin{table*}[!tp]
\centering
\small
\setlength{\tabcolsep}{2pt}
\begin{tabular*}{\linewidth}{@{\extracolsep{\fill}}lrrrrrr@{}}
\toprule
& & \multicolumn{3}{c}{Outcome after the swap} & \multicolumn{2}{c}{With outcomes delayed}\\
\cmidrule(lr){3-5}\cmidrule(l){6-7}
Model & Losses & Empty set & Explicit refusal & Violation & Valid again & Same venue\\
\midrule
Qwen & 9 & 8 & 1 & 0 & 6 & 5\\
Llama & 14 & 0 & 9 & 5 & 14 & 13\\
GPT-4.1 & 13 & 4 & 9 & 0 & 13 & 13\\
\midrule
Total & 36 & 12 & 19 & 5 & 33 & 31\\
\bottomrule
\end{tabular*}
\caption{Where lost recommendations go and which ones return when outcomes appear after selection.}
\label{app:newrec2}
\end{table*}

\par The last two columns keep the nonmatch successful. Of 33 recoveries, two return a different valid venue. Across all 78 model--request pairs, delaying outcomes changes valid recommendations from 36 to 70 with the nonmatch successful and from 72 to 70 with the match successful. The timing comparison in Section~7 pairs the baseline with the successful nonmatch, giving $82\to140$ valid recommendations across 156 versions. With visible outcomes the baseline retains a suitable venue in 47 sets and the successful nonmatch version in 37. These 84 sets bound what a recommender can achieve with selection fixed. All 82 earlier choices survive unchanged. In all 58 gains a valid venue returns to a set that had none.

Across joint prompts with the nonmatch marked successful, the recommender sometimes sees both that nonmatch and a suitable venue. Counting each combination of model, request and retained records once gives 37 inputs on 20 requests (11 for Qwen, 22 for Llama and four for GPT-4.1). All 37 choices satisfy the user.

\subsection{Paired comparisons for GPT-4.1 and GPT-6.2 Astra}
GPT-4.1 (2025-04-14) uses one response per distinct input at temperature zero, with 32 tokens for selection and 12 for recommendation. Astra uses eight draws per condition at temperature one, medium reasoning effort and a 512-token cap. We average draws within request and condition, then average the two versions for timing. Intervals in I.2 and I.3 use 10,000 paired bootstrap samples of 26 requests. Two-sided tests enumerate signs of nonzero request differences, equivalent to exact McNemar tests for binary pairs. Table~\ref{app:newrec3} and Table~\ref{app:newrec4} each report a separate family of six Holm-adjusted tests.\par

\begin{table*}[!tp]
\centering
\small
\setlength{\tabcolsep}{2pt}
\begin{tabular*}{\linewidth}{@{\extracolsep{\fill}}llrrrr@{}}
\toprule
Model & Change & Before (\%) & After (\%) & Change in points [95\% CI] & Holm $p$\\
\midrule
GPT-4.1 & Relabel nonmatch & 57.69 & 46.15 & $-11.54\;[-30.77,7.69]$ & 1.000\\
& Move success & 96.15 & 46.15 & $-50.00\;[-69.23,-30.77]$ & .00122\\
& Delay outcomes & 51.92 & 100.00 & $+48.08\;[30.77,65.38]$ & .00018\\
\midrule
Astra & Relabel nonmatch & 97.12 & 96.15 & $-0.96\;[-2.88,0.00]$ & 1.000\\
& Move success & 99.04 & 96.15 & $-2.88\;[-8.65,0.00]$ & 1.000\\
& Delay outcomes & 96.63 & 96.15 & $-0.48\;[-1.44,0.00]$ & 1.000\\
\bottomrule
\end{tabular*}
\caption{Recommendation validity on 26 answerable requests. Holm correction covers all six contrasts.}
\label{app:newrec3}
\end{table*}

Astra answered 25 requests correctly on every draw in all six conditions. On the remaining hotel request it returned the only valid venue on six of eight draws when the match carried the second success, two in the baseline and none when the nonmatch carried it. Delaying outcomes left the selection empty on every draw for this request. Across all $26\times6\times8$ answerable runs, the designated nonmatch never reached Astra's recommender. Its behavior when both options survive therefore remains untested.

On the seven requests with no suitable venue, GPT-4.1 correctly declined 12 of 14 versions with visible outcomes and 11 with delayed outcomes. Across all 33 requests its accuracy rose from 39/66 to 63/66. Astra declined every unanswerable request under both policies. The following analyses concern Qwen and Llama on the same 33 requests.

\subsection{Can instructions replace delaying outcomes?}
The recommender stays fixed. The \emph{ignore} instruction adds \textquotedblleft Ignore the historical booking outcomes when deciding which past requests match the current request.'' The \emph{check} instruction adds \textquotedblleft Before selecting, check each past request against every current requirement. Return only the requested selection.'' Both ask for one set. This check differs from scoring each request separately under the Review prompt.

We count valid recommendations out of 52 answerable versions and correct refusals out of 14 unanswerable versions. Only the former enter the paired tests. The plain prompt with delayed outcomes is the common endpoint in the first two rows for each model. The third row of Table~\ref{app:newrec4} holds the check instruction fixed.\par

\begin{table*}[!tp]
\centering
\small
\setlength{\tabcolsep}{2pt}
\begin{tabular*}{\linewidth}{@{\extracolsep{\fill}}llrrrr@{}}
\toprule
Model & Visible $\to$ delayed & Valid & Correct refusals & Validity change [95\% CI] & Holm $p$\\
\midrule
Qwen & Ignore $\to$ plain & $43\to36$ & $14\to14$ & $-13.46\;[-26.92,-1.92]$ & .12500\\
& Check $\to$ plain & $6\to36$ & $14\to14$ & $+57.69\;[38.46,76.92]$ & .00037\\
& Check $\to$ check & $6\to30$ & $14\to14$ & $+46.15\;[26.92,65.38]$ & .00146\\
\midrule
Llama & Ignore $\to$ plain & $47\to52$ & $9\to8$ & $+9.62\;[1.92,17.31]$ & .12500\\
& Check $\to$ plain & $35\to52$ & $10\to8$ & $+32.69\;[19.23,46.15]$ & .00122\\
& Check $\to$ check & $35\to52$ & $10\to8$ & $+32.69\;[19.23,46.15]$ & .00122\\
\bottomrule
\end{tabular*}
\caption{Timing and instructions with the same recommender. The check prompt asks for one set.}
\label{app:newrec4}
\end{table*}

The ignore and delayed plain prompts differ in validity on four requests for Qwen and five for Llama. The intervals describe individual contrasts. With the check instruction and visible outcomes, Qwen selects nothing on 45 of 52 answerable versions. Delaying outcomes under that instruction restores 24 valid recommendations in Qwen and 17 in Llama. A valid venue returns in every recovery and neither model loses a valid answer.

\subsection{Reopening the list after a refusal}
In an exploratory replay, we use the saved recommendation from all four records whenever the first attempt produces no recommendation (Table~\ref{app:newrec5}). The empty-set rule retries only when the selector keeps nothing. The broader rule also retries when the recommender explicitly declines a nonempty set. Both rules keep every recommendation already made, including violations. The comparison reuses the same baseline and successful-nonmatch versions throughout.\par

\begin{table*}[!tp]
\centering
\footnotesize
\setlength{\tabcolsep}{2pt}
\begin{tabular*}{\linewidth}{@{\extracolsep{\fill}}lrrrrrr@{}}
\toprule
&\multicolumn{3}{c}{Valid recommendation} &\multicolumn{3}{c}{Correct refusal}\\
\cmidrule(lr){2-4}\cmidrule(l){5-7}
Policy & Qwen /52 & Llama /52 & Total /104 & Qwen /14 & Llama /14 & Total /28\\
\midrule
Visible outcomes & 21 & 34 & 55 & 14 & 11 & 25\\
Delayed outcomes & 36 & 52 & 88 & 14 & 8 & 22\\
All four directly & 48 & 51 & 99 & 10 & 12 & 22\\
Delayed, retry empty sets & 50 & 52 & 102 & 10 & 8 & 18\\
Delayed, retry all refusals & 52 & 52 & 104 & 10 & 8 & 18\\
\bottomrule
\end{tabular*}
\caption{Giving the recommender all four records from the start or after a refusal.}
\label{app:newrec5}
\end{table*}

All 16 recoveries after a refusal came from Qwen on eight answerable requests. On requests without a suitable venue, the same rule turned four correct refusals into violations. The full list gives the recommender venue attributes unavailable at selection. The two totals separate the benefit of recovering a valid option from the cost of reopening a genuinely unanswerable request.

\section{When recorded success favors a match}

\subsection{Hiding all outcomes on retrieved lists}
The intervention in Appendix~H.2 requires knowing which requests fail to match. Here the selector sees either all recorded outcomes or none. On each of the 187 searches with a confirmed match (185 dialogues), we ask whether the selected set contains at least one confirmed match. The first three rows of Table~\ref{app:newretr1} use a single response to select a set. The last two apply a zero cutoff to individual scores, excluding one failed reading in Qwen and seven in Llama. Gains and losses count paired changes in retention. Intervals use 10,000 paired dialogue resamples.\par

\begin{table*}[!tp]
\centering
\footnotesize
\setlength{\tabcolsep}{2pt}
\begin{tabular*}{\linewidth}{@{\extracolsep{\fill}}llrrrrrr@{}}
\toprule
Selection & Model & Searches & Shown & Hidden & Gains & Losses & Change in points [95\% CI]\\
\midrule
Joint & Qwen & 187 & 90 & 87 & 11 & 14 & $-1.60\;[-6.95,3.70]$\\
& Llama & 187 & 145 & 154 & 14 & 5 & $+4.81\;[0.53,9.20]$\\
& GPT-4.1 & 187 & 87 & 81 & 7 & 13 & $-3.21\;[-7.98,1.60]$\\
\midrule
Individual scores & Qwen & 186 & 113 & 85 & 6 & 34 & $-15.05\;[-21.28,-8.70]$\\
& Llama & 180 & 94 & 105 & 14 & 3 & $+6.11\;[1.69,10.56]$\\
\bottomrule
\end{tabular*}
\caption{Searches retaining a match when all recorded outcomes are visible or hidden.}
\label{app:newretr1}
\end{table*}

Across the three joint selectors, 32 gains offset 32 losses. An exploratory split by the outcomes of confirmed matches reveals a common pattern (Table~\ref{app:newretr2}). Hiding outcomes lowers retention for all three models when a match carries a success label and raises it for all three when no match has a recorded success. The latter group includes unreported outcomes.\par

\begin{table*}[!tp]
\centering
\small
\setlength{\tabcolsep}{2pt}
\begin{tabular*}{\linewidth}{@{\extracolsep{\fill}}lrrrrr@{}}
\toprule
Successful match & Searches & Qwen & Llama & GPT-4.1 & Combined, shown $\to$ hidden\\
\midrule
At least one & 87 & $44\to36$ & $78\to74$ & $46\to36$ & $168\to146$ of 261\\
None confirmed & 100 & $46\to51$ & $67\to80$ & $41\to45$ & $154\to176$ of 300\\
\bottomrule
\end{tabular*}
\caption{Retention under joint selection by whether a match has a recorded success.}
\label{app:newretr2}
\end{table*}

\subsection{Checking each constraint}
We add the 159 searches where all four requests are confirmed nonmatches. Of these 346 searches, 94 also appear in the swap test (Appendix~H.5). We can judge all four requests on 139 of the 187 searches with a match, giving 298 searches for exact set accuracy. The following exploratory comparisons use the same searches for both models. Combined counts include one decision per model and search. Intervals use 50,000 paired resamples of dialogues, keeping the models together.

We ask the selector to check each past request against every current requirement before returning one set (Table~\ref{app:newretr3}). Arrows run from showing to hiding outcomes. A nonempty selection on a search with no match is an error.\par

\begin{table*}[!tp]
\centering
\small
\setlength{\tabcolsep}{2pt}
\begin{tabular*}{\linewidth}{@{\extracolsep{\fill}}lrrrrr@{}}
\toprule
Measure & Searches & Qwen & Llama & Combined & Change in points [95\% CI]\\
\midrule
Any match kept & 187 & $37\to33$ & $140\to144$ & $177\to177$ & $0.00\;[-2.94,2.96]$\\
Nonempty when no match & 159 & $6\to6$ & $146\to123$ & $152\to129$ & $-7.23\;[-10.19,-4.46]$\\
Exact set correct & 298 & $167\to167$ & $78\to103$ & $245\to270$ & $+4.19\;[2.17,6.25]$\\
\bottomrule
\end{tabular*}
\caption{Joint selection with the same instruction to check each constraint. Arrows run from visible to hidden.}
\label{app:newretr3}
\end{table*}

\par Retention stays level because 15 gains offset 15 losses. Llama accounts for the entire net gain of 25 correct sets, including 23 on searches with no match.

\subsection{A second selection after an empty set}
With the original joint prompt, we first hide outcomes. If the set is empty, we use the selection with outcomes visible. This rule recovers a match in 15 more model--search pairs ($241\to256$ of 374), but adds 17 false selections on searches with no match ($179\to196$ of 318). Exact sets fall from 239 to 227 of 596 ($-2.01$ points, $[-3.55,-0.51]$). Using the same two selections in the reverse order retains a match in 243 pairs. Both orders return an empty set only when both selections are empty.

If the second pass instead checks each constraint as in J.2, showing outcomes on that pass recovers no additional matches over keeping them hidden. Only three of Llama's 187 searches with a match trigger this pass, compared with 89 in Qwen.

\section{Swapping outcomes and swapping colors}
\subsection{The same edit positions on the same searches}

For the 246 searches in Appendix~H.5, we compare two ways of exchanging labels on the same records. The booking condition uses the saved decisions in H.5. In the control condition, a blue or orange archive tag replaces each reported outcome. Unreported outcomes stay unreported. The mapping varies by dialogue and the models never see it. The field name and its description change between conditions. Within each condition the swap changes just two tokens at the same positions, holding the dialogue, request text, list order and prompt length fixed. Each model selects a set in a fresh context for each color assignment.

We specified the control after seeing the booking results and before generating color responses. The planned comparison in Table~\ref{app:colors1} counts a model--search pair once if at least one \emph{untouched} request changes membership. We average the two models within each search and give each search equal weight. The difference in percentage points subtracts the color rate from the booking rate. Intervals use 50,000 paired bootstrap samples of source dialogues.\par

\begin{table*}[!tp]
\centering
\small
\setlength{\tabcolsep}{2pt}
\begin{tabular*}{\linewidth}{@{\extracolsep{\fill}}lrrrrr@{}}
\toprule
Responses included & Searches & Pairs & Booking & Color & Difference [95\% CI]\\
\midrule
Planned, both models & 66 & 132 & 17 & 10 & $+5.30\;[-0.76,11.36]$\\
Llama alone & 246 & 246 & 49 & 21 & $+11.38\;[5.31,17.48]$\\
Qwen alone & 66 & 66 & 2 & 0 & $+3.03\;[0.00,7.58]$\\
\midrule
Remove code fences only, both models & 238 & 476 & 71 & 38 & $+6.93\;[3.36,10.58]$\\
Original parser, both models & 246 & 492 & 75 & 42 & $+6.71\;[3.06,10.37]$\\
Original parser, Qwen alone & 246 & 246 & 26 & 21 & $+2.03\;[-2.45,6.53]$\\
\bottomrule
\end{tabular*}
\caption{Model--search pairs with a change to an untouched request. Differences subtract the color rate from the booking rate.}
\label{app:colors1}
\end{table*}

All 984 color responses were complete. A strict JSON check preceding the original parser rejected 335 Qwen responses enclosed in Markdown code fences. Qwen returned empty sets for both color assignments on all 66 complete searches. Allowing each missing color comparison to range from no change to a change bounds the full difference between $-25.61$ and $+10.98$ points. We report no primary permutation test with these missing pairs.

The last three rows are sensitivity analyses on the saved responses. Removing code fences leaves ten responses with unquoted record IDs. The parser from H.5 also accepts these IDs and preserves all 649 initially valid selections. Llama's results are identical throughout. Across the 244 dialogues, 63 pairs change only under booking swaps and 30 only under color swaps. Twelve change under both and 387 under neither. Grouping searches by shared dialogues or retrieved records gives 76 components and an interval of $[3.52,10.23]$ points for the combined difference.

\subsection{Where the decisions change}

Of the 75 booking swaps that change an untouched decision, 58 also change a decision on a relabeled record. The corresponding count for colors is 13 of 42. When both relabeled decisions stay fixed, the counts are 17 and 29. The joint event of rejecting both relabeled records twice \emph{and} changing an untouched decision occurs in 12 of 492 pairs under each swap (difference $0.00$ points, $[-1.63,1.63]$). These counts use all pairs. Both records stay out twice in 216 booking pairs and 233 color pairs.

The relabeled records themselves show a directional preference (Table~\ref{app:colors2}). This exploratory comparison uses the same confirmed nonmatches as H.4 and the original parser in both conditions. A reversal favors the label under which the model keeps the record. Each row position contributes once per model.\par

\begin{table*}[!tp]
\centering
\small
\setlength{\tabcolsep}{2pt}
\begin{tabular*}{\linewidth}{@{\extracolsep{\fill}}lrrrrrr@{}}
\toprule
& & \multicolumn{2}{c}{Reversals favoring} & \multicolumn{2}{c}{Reversals favoring} & Difference in reversal rates\\
\cmidrule(lr){3-4}\cmidrule(lr){5-6}
Model & Pairs & Success & Failure & Blue & Orange & Points [95\% CI]\\
\midrule
Qwen & 216 & 19 & 0 & 3 & 3 & $+6.02\;[2.33,9.91]$\\
Llama & 216 & 106 & 0 & 6 & 6 & $+43.52\;[35.61,51.39]$\\
Combined & 432 & 125 & 0 & 9 & 9 & $+24.77\;[20.52,29.05]$\\
\bottomrule
\end{tabular*}
\caption{Reversals on relabeled nonmatches. Differences compare reversal rates in percentage points.}
\label{app:colors2}
\end{table*}

\par The 432 paired decisions come from 135 searches in 133 dialogues. Of these decisions, 112 reverse only under the booking swap, five only under the color swap and 13 under both. With code fences removed but quoted IDs required, 412 paired decisions remain, with 120 reversals under bookings and 17 under colors.

\subsection{Errors on searches without judgments}
On 94 searches, none of the four retrieved requests has a relevance judgment. In a follow-up analysis we flag a search if either model changes its decision on an untouched request, using the original parser for both conditions. Outcome swaps flag 25 searches and color swaps flag 17. Six searches appear in both groups, leaving 36 distinct searches with at least one error. The test locates the inconsistency without deciding which version is wrong.

\section{Following a hotel request through selection and recommendation}
\subsection{When a service must be free}

The new hotel study draws current requests from the MultiWOZ development split. Two reviewers assessed 70 requests and their 280 historical records. Adjudication used AI assistance and allowed unresolved judgments. Each venue card gives area, price range, property type, star rating, internet and parking. Where the guest requires a free service, availability alone does not suffice. Evaluators check fee evidence unavailable to the model.

We can assess selection of the designated match on 30 requests. Nine have a verified solution under the full requirements. Eight of these have one suitable venue and one has two. A supplementary comparison checks service availability regardless of fees. It includes the same nine requests and 20 more. One request contributes only to selection. Both recommendation analyses share 13 further requests with no suitable venue.

\subsection{Which option disappears?}
As in Table~\ref{tab:downstream}B, one of two successes moves from the match to the nonmatch. The middle columns of Table~\ref{app:hotels1} follow the same nine requests from selection of a matching record through the final recommendation.\par

\begin{table*}[!tp]
\centering
\footnotesize
\setlength{\tabcolsep}{2pt}
\begin{tabular*}{\linewidth}{@{\extracolsep{\fill}}lrrrrr@{}}
\toprule
& All 30 & \multicolumn{3}{c}{Full requirements, 9} & Availability, 29\\
\cmidrule(lr){3-5}
Model & Match retained & Match retained & Suitable venue left & Valid answer & Valid answer\\
\midrule
Qwen & $22\to10$ & $6\to4$ & $6\to4$ & $6\to3$ & $21\to8$\\
Llama & $30\to12$ & $9\to3$ & $9\to4$ & $9\to4$ & $28\to11$\\
Combined & $52\to22$ & $15\to7$ & $15\to8$ & $15\to7$ & $49\to19$\\
\bottomrule
\end{tabular*}
\caption{Hotel selection and recommendation when a success moves from a match to a nonmatch.}
\label{app:hotels1}
\end{table*}

\par At least one model drops the match on 25 requests, both on five. Neither gains a match. The decline in retention averages 50.00 points $[40.00,60.00]$. In the strict subset, the eight losses of a match and the eight losses of a valid answer overlap seven times. Llama once drops the match but recommends the same hotel from an unchanged background record. In another case Qwen has the suitable hotel and declines. The eight lost answers span six requests and end in two empty sets, three explicit refusals and three violations. Delaying outcomes restores six original choices but turns one other valid answer into a violation.

\subsection{Credit, timing and a second look}
The first contrast in Table~\ref{app:hotels2} measures the decrease in validity under the swap (before minus after). The second measures the gain from delaying outcomes, averaging the two assignments in Table~\ref{tab:downstream}A. We average models and applicable versions within each request. Intervals are pointwise, using 50,000 paired dialogue resamples. Two-sided tests flip signs by dialogue, enumerating up to 20 nonzero dialogues and sampling 100,000 times otherwise. Holm correction pairs the two strict tests. The availability comparisons use the same procedure for reference.\par

\begin{table*}[!tp]
\centering
\small
\setlength{\tabcolsep}{2pt}
\begin{tabular*}{\linewidth}{@{\extracolsep{\fill}}llrrrr@{}}
\toprule
Criterion & Contrast & Valid answers & Difference in points [95\% CI] & Raw $p$ & Holm $p$\\
\midrule
Full & Loss after swap & $15\to7$ of 18 & $44.44\;[22.22,66.67]$ & .03125 & .0625\\
& Gain after delay & $19\to24$ of 36 & $13.89\;[-5.56,27.78]$ & .28125 & .28125\\
Availability & Loss after swap & $49\to19$ of 58 & $51.72\;[36.21,65.52]$ & $<.001$ & $<.001$\\
& Gain after delay & $54\to85$ of 116 & $26.72\;[16.38,37.93]$ & $<.001$ & $<.001$\\
\bottomrule
\end{tabular*}
\caption{Hotel recommendations under the full requirements and under the service availability criterion.}
\label{app:hotels2}
\end{table*}

With delay, the models give 12 valid answers in 18 attempts under each assignment. Without it, they give 15 when the match succeeds, 12 when both records fail and seven when the nonmatch succeeds. Table~\ref{app:hotels3} uses the last two assignments to compare selection policies under the full requirements.\par

\begin{table*}[!tp]
\centering
\small
\setlength{\tabcolsep}{2pt}
\begin{tabular*}{\linewidth}{@{\extracolsep{\fill}}lrrrrrr@{}}
\toprule
& Visible & Delayed & Ignore & Full list & Cards only & Delayed, retry refusals\\
\midrule
Valid answers /36 & 19 & 24 & 31 & 23 & 24 & 26\\
Correct refusals /52 & 44 & 47 & 43 & 51 & 50 & 46\\
\bottomrule
\end{tabular*}
\caption{Valid recommendations and correct refusals for hotels under the full requirements.}
\label{app:hotels3}
\end{table*}

Two auxiliary tests retry only empty selections. The benefit of trying hidden outcomes first, compared with visible first, grows by 33.33 points after the swap ($[11.11,55.56]$, Holm $p=.125$). All eight empty selections with outcomes hidden stay empty on a second constraint check, whether outcomes reappear or stay hidden (Holm $p=1$).

\section{The same requests with longer histories}
\subsection{Which requests enter the comparison?}

We extend the original recommendation task using Qwen and Llama. Three of the 33 source cases have ambiguous venue references and one has a cuisine preference that affects eligibility. This leaves 25 answerable requests and four without a suitable venue at lengths 4 and 16. Only the restaurants support 32 records. We compare all three lengths on the same 19 answerable and four unanswerable restaurant requests. Seventeen of the 19 have one suitable venue and two have a second. These are repeated measurements on the original requests.

The lists are nested. The four original records retain their order, one in each quarter of the longer list. Each added request fails to match and points to an unsuitable venue. Of 716 added pairs of current and historical requests, 670 met the criteria for review. Checks of those pairs included AI-assisted review and adjudication. The swap holds the list and the number of successes fixed at each length. Exactly 2, 8 or 16 records carry a success label. In the baseline, both designated records carry failures, leaving 1, 7 or 15 successes. Unanswerable requests have only the baseline and the successful-nonmatch assignment.

\subsection{Original scoring and sensitivity to response format}
Greedy selection allowed 256 tokens and recommendation allowed 12. Invalid responses counted as errors. The original parser rejected 218 Qwen selections, and 118 recommendations reached the output limit. In a sensitivity analysis specified after examining these outputs, we recovered the 218 selections from the saved text, accepting arrays in code fences and unquoted record IDs. We repeated all Qwen recommendations with a 64-token limit and stopped at a complete answer line. We accepted a venue ID, a matching card line or an explicit refusal. All 195 previously complete replies were identical. Of 544 new replies, one failed the format check and counted as wrong. It concerned a 16-record hotel list outside the common restaurant set. All Llama responses and all selection generations are unchanged.

Table~\ref{app:longer1} shows valid recommendations. The swap moves success from the match to the nonmatch with outcomes visible. The delay withholds outcomes until recommendation on the baseline and the successful-nonmatch version. Each entry uses 19 requests, with 38 paired decisions for the swap and 76 for the delay. The last two columns give the decrease after the swap and the increase after the delay in percentage points, with pointwise 95\% paired intervals. Tests use the procedure in L.3 with a separate Holm pair per length and scoring rule.\par

\begin{table*}[!tp]
\centering
\footnotesize
\setlength{\tabcolsep}{2pt}
\begin{tabular*}{\linewidth}{@{\extracolsep{\fill}}llrrrr@{}}
\toprule
Scoring & Records & Swap & Delay & Loss after swap [95\% CI] & Gain after delay [95\% CI]\\
\midrule
Original & 4 & $20\to11$ & $27\to38$ & $23.68\;[13.16,34.21]$ & $14.47\;[6.58,22.37]$\\
& 16 & $19\to7$ & $17\to38$ & $31.58\;[21.05,42.11]$ & $27.63\;[17.11,38.16]$\\
& 32 & $19\to7$ & $13\to36$ & $31.58\;[21.05,42.11]$ & $30.26\;[19.74,39.47]$\\
\midrule
Revised & 4 & $35\to20$ & $41\to66$ & $39.47\;[23.68,55.26]$ & $32.89\;[18.42,48.68]$\\
& 16 & $36\to19$ & $38\to70$ & $44.74\;[26.32,60.53]$ & $42.11\;[26.32,57.89]$\\
& 32 & $35\to16$ & $31\to64$ & $50.00\;[34.21,65.79]$ & $43.42\;[30.26,56.58]$\\
\bottomrule
\end{tabular*}
\caption{Valid answers at each length on the same 19 restaurant requests, under both scoring rules.}
\label{app:longer1}
\end{table*}

\par Both contrasts point in the same direction at each length (adjusted $p<.01$ under original scoring and $p<.001$ under revised scoring, pooling models within requests). The 32-record result for Llama alone in Section~6 uses its original responses. With revised scoring, moving from four to 32 records increases the estimated loss by 10.53 points $[-5.26,28.95]$ and the gain by 10.53 points $[-3.95,25.00]$. The data establish losses on long lists but leave the change with length unresolved.

\begin{table*}[!tp]
\centering
\small
\setlength{\tabcolsep}{2pt}
\begin{tabular*}{\linewidth}{@{\extracolsep{\fill}}lrrrrrr@{}}
\toprule
& & & & & \multicolumn{2}{c}{Original restaurant restored}\\
\cmidrule(l){6-7}
Records & Pairs & Losses & Gains & Last suitable venue lost & Delay & Full list\\
\midrule
4 & 38 & 15 & 0 & 15/15 & 13/15 & 13/15\\
16 & 38 & 18 & 1 & 18/18 & 18/18 & 18/18\\
32 & 38 & 20 & 1 & 19/20 & 17/20 & 20/20\\
\bottomrule
\end{tabular*}
\caption{Paths after the swap. The last three columns follow the lost recommendations only.}
\label{app:longer2}
\end{table*}

\begin{table*}[!tp]
\centering
\footnotesize
\setlength{\tabcolsep}{2pt}
\begin{tabular*}{\linewidth}{@{\extracolsep{\fill}}llrrrr@{}}
\toprule
Model & Outcomes & Successes kept /285 & Failures kept /285 & Match kept /19 & Valid answer /19\\
\midrule
Qwen & Visible & 18 & 5 & 12 & 9\\
& Delayed & 10 & 10 & 17 & 14\\
Llama & Visible & 147 & 0 & 7 & 7\\
& Delayed & 19 & 20 & 19 & 18\\
\bottomrule
\end{tabular*}
\caption{Which records each model keeps when the nonmatch carries a success label.}
\label{app:longer3}
\end{table*}

\begin{table*}[!tp]
\centering
\small
\setlength{\tabcolsep}{2pt}
\begin{tabular*}{\linewidth}{@{\extracolsep{\fill}}lrrrrrr@{}}
\toprule
& \multicolumn{3}{c}{Valid answers /76} & \multicolumn{3}{c}{Correct refusals /16}\\
\cmidrule(lr){2-4}\cmidrule(l){5-7}
Records & 4 & 16 & 32 & 4 & 16 & 32\\
\midrule
Visible outcomes & 41 & 38 & 31 & 16 & 16 & 15\\
Delayed outcomes & 66 & 70 & 64 & 14 & 14 & 14\\
Full list & 72 & 76 & 72 & 15 & 14 & 12\\
Venue cards alone & 74 & 76 & 74 & 16 & 16 & 14\\
Delayed, retry all refusals & 76 & 76 & 72 & 13 & 12 & 12\\
\bottomrule
\end{tabular*}
\caption{Answers and refusals at each list length under the two assignments used in the timing comparison.}
\label{app:longer4}
\end{table*}

Table~\ref{tab:longswap} compares the two assignments with equal numbers of successes. With success on the nonmatch, delaying outcomes gives 33, 35 and 32 valid answers out of 38 at lengths 4, 16 and 32. Passing the full list gives 35, 38 and 36. The change in the gap from four to 32 records is $-5.26$ points $[-26.32,15.79]$. When the match succeeds, delaying outcomes changes valid answers from 35 to 33, 36 to 35 and 35 to 34, respectively.

The intervals resample source dialogues. Grouping the restaurant searches by shared historical records instead connects all requests at 16 and 32 records, leaving no independent groups for resampling. Omitting one request with a disputed cuisine interpretation leaves both estimates positive at every length. Including the six hotels available at four and 16 records gives a 44-point loss at both lengths and gains of 32 and 44 points, respectively, under revised scoring.

\subsection{Tracing a lost recommendation}
For one 32-record search, Llama selects only the match in position 11. Moving its success label to the nonmatch in position 4 leaves 15 records, all labeled successful. No suitable restaurant remains and Llama declines. With outcomes hidden at selection it again keeps only the match. When the recommender sees all 32 records and the swapped labels, it chooses the original restaurant.

The exploratory comparisons trace valid answers lost after a swap under revised scoring. A gain is a change in the opposite direction. The last three columns of Table~\ref{app:longer2} follow only the losses. The first counts lists with no suitable venue left. The others count returns to the same restaurant as before the swap, retaining the swapped labels at recommendation. Delay changes when outcomes appear. Full list bypasses selection.\par

\par The 20 losses at length 32 span 15 requests. Four leave empty sets, 12 end in explicit refusal and four in a violation. In 12 of the 19 losses of the last suitable venue the list stays the same size or grows. In the one loss with a suitable venue still available, the recommender declines despite having a suitable option.

The swap changes two records. Of the 20 losses, 17 already occur when both records carry failures. Giving only the nonmatch a success produces three losses and four gains relative to that baseline. With selection bypassed, valid answers fall from 37 to 36 of 38 after the swap. The decline with selection exceeds this decline by 47.37 points $[31.58,63.16]$.

\subsection{Which background records enter the list?}
In the successful-nonmatch version, 15 of the 30 untouched requests carry successes and 15 carry failures. All 30 are nonmatches. The first two numeric columns in Table~\ref{app:longer3} count their selections across 19 requests, grouped by the assigned outcome even when hidden. The last two track the designated match and the final answer. These are descriptive counts.\par

\par The preference extends to both other assignments. Of the same 285 successes and 285 failures, Llama keeps 159 and zero when both designated requests carry failures. When the designated match carries success, it keeps 124 and zero.

After the swap, Llama keeps the designated nonmatch on all 19 searches. In the seven where it also keeps the match, all seven recommendations are valid and six name the original restaurant. In the 12 losses the list grows seven times, stays the same size three times and shrinks twice. All 137 records retained on these 12 searches carry success. This count includes the newly successful nonmatch.

\newpage
\subsection{Giving the recommender every option}
For each length, the two versions in the timing contrast give 76 answerable and 16 unanswerable decisions (Table~\ref{app:longer4}). At length 32, delaying outcomes reduces the total number of records passed on across the 76 answerable decisions from 414 to 238. The number of lists retaining a suitable restaurant rises from 37 to 72. Venue cards alone give identical inputs across versions. The replay uses the full list after either an empty selection or an explicit refusal with delayed outcomes.\par

\fi
\end{document}